%% file: main.tex
\documentclass[11pt]{article}

\usepackage[preprint]{acl}

\usepackage{times}
\usepackage{latexsym}

\usepackage[T1]{fontenc}

\usepackage[utf8]{inputenc}

\usepackage{microtype}

\usepackage{inconsolata}

\usepackage{graphicx}

\usepackage{amsmath}
\usepackage{fvextra}
\usepackage{tcolorbox}
\usepackage{booktabs}
\usepackage{placeins}
\usepackage{tabularx}
\usepackage{xcolor}
\usepackage{array}
\usepackage{subcaption}
\usepackage{colortbl}
\usepackage{tikz}

\definecolor{cuecolor}{HTML}{1F5FA6}

\colorlet{ctx}{blue!70!black}
\colorlet{men}{orange!90!black}
\colorlet{rel}{teal!80!black}
\colorlet{rdo}{violet!85!black}
\colorlet{outc}{black!70}
\colorlet{segctx}{ctx!18}
\colorlet{segmen}{men!22}
\colorlet{segcand}{outc!14}
\colorlet{segtail}{rel!18}
\colorlet{seglast}{rdo!18}
\newcolumntype{L}{>{\raggedright\arraybackslash}X}
\newcommand{\seg}[3]{{\setlength{\fboxsep}{1.2pt}\colorbox{#1}{\strut#2\,{\sffamily\bfseries\tiny\MakeUppercase{#3}}}}}
\newcommand{\shared}[1]{\textcolor{black!45}{#1}}
\usetikzlibrary{arrows.meta,positioning,fit,calc}
\definecolor{attrtitle}{HTML}{3B75AF}
\definecolor{attrdesc}{HTML}{E1812C}

\title{How Does Context Reach the Decision?\\ A Mechanistic Analysis of LLM-based Entity Disambiguation}

\author{Samy Haffoudhi \\
  Télécom Paris, Institut Polytechnique de Paris \\
  \texttt{samy.haffoudhi@@telecom-paris.fr}}

\newcommand{\ph}[1]{\textnormal{\textit{\{#1\}}}}

\begin{document}
\maketitle

\begin{abstract}
LLM rerankers are the state of the art for entity disambiguation (ED), but how they weigh a mention's context against prior knowledge of which entity a name usually denotes is unknown. Using causal interventions on pointwise LLM rerankers, we identify distinct context and mention routes. The candidate entity's title and description read the context, while the title reads the mention, whose representation already encodes a prior over entities. Both signals are then merged onto a shared direction that determines the score. This overall pattern of information flow recurs across six models and explains the rerankers' errors where the context fails to rule out a more popular entity. Removing the mention's influence fixes many such errors but hurts where the popular reading is correct, because the model's internal prior is weaker than Wikipedia link statistics, yet over-weighted relative to the context. Reweighting it with link counts, without retraining, avoids this trade-off and improves accuracy across benchmarks and models. ED fine-tuning, we find, gains mainly in the mention route. The decision forms before the final layer, so an early linear readout increases candidate-scoring throughput by 50\%. We plan to release the code.
\end{abstract}

\section{Introduction}

\input{sections/introduction}

\section{Related Work}

\input{sections/related_work}

\section{Methodology}

\input{sections/methodology}

\section{Experiments}

\input{sections/experiments}

\section{Conclusion}

\input{sections/conclusion}

\section*{Limitations}

\input{sections/limitations}

\FloatBarrier


\bibliography{ed_interp,manual}

\FloatBarrier

\appendix

\input{sections/appendices}

\end{document}

%% file: sections/introduction.tex
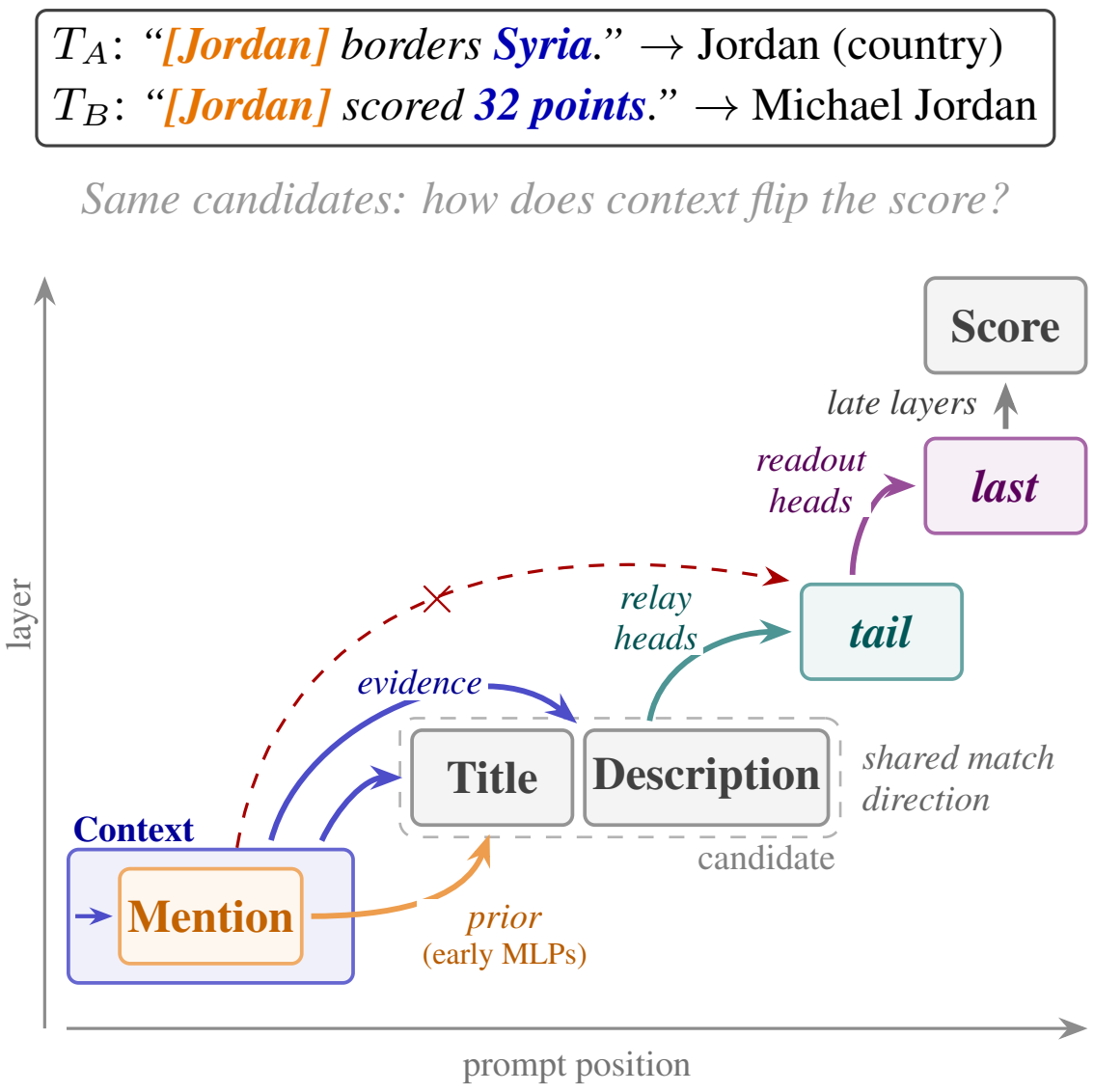
\begin{figure}[t]
\centering
\colorlet{ctx}{blue!70!black}
\colorlet{men}{orange!90!black}
\colorlet{rel}{teal!80!black}
\colorlet{rdo}{violet!85!black}
\colorlet{outc}{black!70}
\begin{tikzpicture}[
  font=\footnotesize,
  seg/.style={draw=#1!60, line width=0.7pt, rounded corners=2pt, fill=#1!6,
    align=center, text=#1!85!black, font=\footnotesize\bfseries,
    minimum height=6.5mm, minimum width=11mm, inner sep=1.5pt},
  route/.style={-{Stealth[length=2.2mm]}, line width=1.1pt, draw=#1!70,
    shorten >=1.5pt, shorten <=1.5pt},
  rlbl/.style={font=\scriptsize\itshape, text=#1!80!black, fill=white,
    inner sep=1pt, align=center},
  axis/.style={-{Stealth[length=2mm]}, line width=0.6pt, draw=black!45},
  axlbl/.style={font=\scriptsize, text=black!55},
  exframe/.style={draw=black!75, line width=0.6pt, rounded corners=2pt, inner sep=3pt},
]

\node[seg=men] (men) at (0.85,0) {Mention};
\node[draw=ctx!60, line width=0.7pt, rounded corners=2pt, fill=ctx!6,
  inner xsep=3.4mm, inner ysep=1.2mm, fit=(men)] (ctx) {};
\node[font=\scriptsize\bfseries, text=ctx!85!black, anchor=south west, inner sep=1pt]
  at (ctx.north west) {Context};
\node[seg=men] at (men) {Mention};
\node[seg=outc] (title) at (2.78,0.95) {Title};
\node[seg=outc, right=0.6mm of title] (desc) {Description};
\node[seg=rel] (tail) at (5.45,1.95) {\textit{tail}};
\node[seg=rdo] (last) at (6.3,2.95)  {\textit{last}};
\node[seg=outc] (score) at (6.3,4.05) {Score};

\node[draw=black!30, dashed, line width=0.5pt, rounded corners=3pt, inner sep=2pt,
  fit=(title)(desc)] (cand) {};
\node[font=\scriptsize, text=black!50, anchor=north east, inner sep=1pt]
  at (cand.south east) {candidate};
\node[font=\scriptsize\itshape, text=black!60, align=left, anchor=west, inner sep=1pt]
  at ([xshift=1mm]cand.east) {shared match\\direction};

\draw[route=ctx] ([xshift=-2.5mm]ctx.north east) to[out=65, in=180] (title.west);
\draw[route=ctx] ([xshift=4mm]ctx.north) to[out=75, in=140]
  node[rlbl=ctx, pos=0.55, above=0pt] {evidence} (desc.north west);
\draw[-{Stealth[length=1.6mm]}, line width=0.8pt, draw=ctx!70, shorten >=1pt]
  ([xshift=0.6mm]ctx.west) -- (men.west);
\draw[route=men] (men.east) to[out=0, in=-110]
  node[rlbl=men, pos=0.5, below right=-1pt] {prior\\[-1pt]{\upshape\tiny(early MLPs)}} (title.south);
\draw[route=rel] ([xshift=-4mm]desc.north) to[out=80, in=180] node[rlbl=rel, pos=0.5, above left=-1pt] {relay\\heads} (tail.west);
\draw[route=rdo] ([xshift=-2mm]tail.north) to[out=90, in=180] node[rlbl=rdo, pos=0.5, above left=-1pt] {readout\\heads} (last.west);
\draw[route=outc] (last) -- node[rlbl=outc, left=4pt] {late layers} (score);

\draw[-{Stealth[length=1.8mm]}, dashed, line width=0.6pt, red!65!black, shorten >=2pt]
  ([xshift=1.8mm]ctx.north) to[out=80, in=170, looseness=1.1] node[pos=0.5, font=\normalsize\bfseries, text=red!65!black] (x) {$\times$} (tail.north west);
\draw[axis] ([yshift=-3mm]ctx.south west) -- ([yshift=-3mm]ctx.south -| last.east)
  node[axlbl, pos=0.5, below=0.5pt] {prompt position};
\draw[axis] ([xshift=-1.5mm, yshift=-3mm]ctx.south west) -- ([xshift=-1.5mm]ctx.west |- score.north)
  node[axlbl, pos=0.55, above, rotate=90, inner sep=1pt] {layer};

\node[anchor=south west, align=left, inner sep=0pt] (ex)
  at ([xshift=-1mm, yshift=10mm]ctx.west |- score.north) {%
  $T_A$: \emph{``\textcolor{men}{\textbf{[Jordan]}} borders \textcolor{ctx}{\textbf{Syria}}.''} $\to$ Jordan (country)\\[2pt]
  $T_B$: \emph{``\textcolor{men}{\textbf{[Jordan]}} scored \textcolor{ctx}{\textbf{32 points}}.''} $\to$ Michael Jordan};
\node[exframe, fit=(ex)] (exf) {};
\node[font=\footnotesize\itshape, text=gray!80, below=1mm of exf] (q)
  {Same candidates: how does context flip the score?};
\end{tikzpicture}
\caption{Given two contexts of one mention with different referents, 
we trace how context flips an LLM reranker's score for a candidate.
\textcolor{ctx}{Context} is read by the candidate's title and
description; the \textcolor{men}{mention}, whose early MLPs build the prior,
is read mostly by the title. The candidate writes both onto a shared, evolving match
direction, which \textcolor{rel}{relay heads} carry to
\textcolor{rel}{\textit{tail}} (trailing chat-template tokens)
and \textcolor{rdo}{readout heads} to \textcolor{rdo}{\textit{last}} (the
final prompt position), where late layers produce the score. Later
positions do not read the context directly~(\textcolor{red!65!black}{$\times$}).}
\label{fig:circuit}
\vspace{-\baselineskip}
\end{figure}

Entity Disambiguation (ED) is the task of mapping ambiguous mentions of entities in natural language text to entities in a knowledge base (KB), each described by a title and a description. For instance, the mention \textit{Jordan} must be resolved to the country in ``\underline{Jordan} borders
Syria'', but to the basketball player in ``\underline{Jordan} scored 32 points'' (Figure~\ref{fig:circuit}). The mention is the same in both cases: only the context tells the referents apart. ED is an important preprocessing step for information extraction~\citep{martinez-rodriguezInformationExtractionMeets2020},
knowledge-based question answering~\citep{liEfficientOnePassEndtoEnd2020}, and knowledge graph completion~\citep{jiKnowledgeBasePopulation2011}.

ED has long been understood as combining two sources of evidence: the \emph{mention prior}, i.e., how often a mention refers to an entity, and the \emph{context}, i.e., how well the surrounding text fits that entity~\citep{hanGenerativeEntityMentionModel2011}. The prior alone is a strong baseline, and models that lean on it too heavily fail on less popular entities overshadowed by a more popular namesake~\citep{provatorovaRobustnessEvaluationEntity2021}.
The dominant paradigm for ED is
retrieve-and-rerank~\citep{wuScalableZeroshotEntity2020}, and LLM-based pointwise rerankers have pushed the state of the art~\citep{zhangQwen3EmbeddingAdvancing2025,haffoudhiLELALLMBasedEntity2026a}. However, these models remain black boxes: we know they work, but not how they weigh the context against the prior, or why they fail when they do.

Meanwhile, mechanistic interpretability has traced how LLMs recall
facts~\citep{mengLocatingEditingFactual2023,gevaDissectingRecallFactual2023a}, identify entities~\citep{sakataEntityIdentificationLanguage2025}, and assess relevance in retrieval~\citep{chenAxiomaticCausalInterventions2024,liuHowLargeLanguage2025a,chowdhuryProbingRankingLLMs2025}. The internal mechanisms by which LLMs tackle ED, in contrast, remain largely unexplored. Three questions follow: (1)~Which disambiguation cues does an LLM reranker rely on, and where does it fail? (2)~How do the context and the mention prior reach the decision inside the model? (3)~Can this mechanism be used to detect and correct errors?

To answer these questions, we analyze LLM-based pointwise rerankers for ED on
pairs of contexts that share a mention and its candidates but differ in
referent. (1)~Behaviorally, the reranker mostly follows the context, and its
errors are prior-driven: they occur when the context fails to rule out a more
popular entity. (2)~Activation patching and attention knockout show that the
two cues enter the model separately. In middle layers, the candidate's title
and description read the context, while the mention, whose representation
already encodes a prior over entities, is read mainly by the title. Both
signals merge into a single match direction, which a few attention heads carry
to the final position, a flow that recurs across six models from two families. (3)~Removing the mention's influence exposes and fixes many errors but costs accuracy where the popular reading is right: the internal prior is weaker than Wikipedia link
counts, yet over-weighted relative to the context. Reweighting it with
link counts, without retraining, keeps most of the gains without the losses
across benchmarks. The prior should thus be rebalanced, not silenced. ED fine-tuning gains mainly in the mention route, which starts to read the context. 
Finally, since the decision forms well before the final layer, an early linear readout speeds up scoring by 1.5× at inference time.

%% file: sections/related_work.tex
\subsection{Entity Disambiguation}

The mention prior is the strongest cue in
ED~\cite{hanGenerativeEntityMentionModel2011,hoffartRobustDisambiguationNamed2011}, and systems lean on it at the expense of the context. Evaluations mostly cover head entities, which rewards this behavior~\cite{ilievskiSystematicStudyLong2018}; accordingly, systems underperform on tail
entities~\cite{orrBootlegChasingTail2020,chenEvaluatingEntityDisambiguation2021a} and overshadowed ones~\cite{provatorovaRobustnessEvaluationEntity2021}. LLMs now lead at the
candidate selection stage of retrieve-and-rerank pipelines~\cite{wuScalableZeroshotEntity2020,zhouGenDeciderIntegratingNone2024,yeLLMEntityDisambiguator2025,haffoudhiLELALLMBasedEntity2026a,haffoudhiWhenDoesReasoning2026}, but inherit the problem: they favor preferred readings of ambiguous names~\cite{sedovaKnowNotKnow2024} and remain challenged by long-tail
entities~\cite{boscariolEvaluationLLMsLongtail2025}. Remedies add signals
beyond the context~\cite{orrBootlegChasingTail2020,ayoolaImprovingEntityDisambiguation2022a} or debias training against the name-only shortcut~\cite{tasawongEfficientOvershadowedEntity2024}. This evidence is only
behavioral: it establishes that the prior can override the context, but not
where in the model this happens. We instead trace both cues inside LLM-based rerankers,
and use the mechanism itself to detect and correct prior-driven errors.

\subsection{Mechanistic Interpretability}

Mechanistic interpretability reverse-engineers model behavior into the
components that implement it~\cite{elhage2021mathematical}, using causal
interventions such as activation
patching~\cite{mengLocatingEditingFactual2023,wangInterpretabilityWildCircuit2022a}
and attention knockout~\cite{gevaDissectingRecallFactual2023a}. The closest
work studies relevance in neural rankers:
\citet{chenAxiomaticCausalInterventions2024} and
\citet{luPathwayRelevanceHow2025} find term-frequency and BM25-like circuits, \citet{chowdhuryProbingRankingLLMs2025} probe
ranking LLMs for retrieval features, and
\citet{liuHowLargeLanguage2025a} and \citet{wangHowRolePlayShapes2026a,wangRankSteerCanPointwise2026} patch
and steer LLM rankers to trace how relevance judgments form.
\citet{zhangQueryFocusedRetrievalHeads2025,chenAttentionLargeLanguage2025} rerank from attention weights alone.
We use the same pointwise
prompt format, but ED must also arbitrate between the context, which is in the
prompt, and the mention prior, which is not.

In factual recall, early MLPs enrich the subject's representation before
attention heads extract its
attributes~\cite{mengLocatingEditingFactual2023,gevaDissectingRecallFactual2023a,nandaFactFindingAttempting2023}, and \citet{sakataEntityIdentificationLanguage2025} analyze how LMs identify
entities internally. Studies of knowledge conflicts trace the competition
between parametric memory and in-context information to specific attention
heads~\cite{yuCharacterizingMechanismsFactual2023a,ortuCompetitionMechanismsTracing2024a,jinCuttingHeadEnds2024,liTamingKnowledgeConflicts2025} or to a single direction~\cite{minderControllableContextSensitivity2024} and intervene on them to favor one side; ~\citet{sunReDeEPDetectingHallucination2025} decouple
the contributions to detect RAG hallucinations, as do attention maps~\cite{chuangLookbackLensDetecting2024,yuksekgonulAttentionSatisfiesConstraintSatisfaction2023}.
Familiar entities are the hardest to sway with
context~\cite{duContextPriorKnowledge2024}.
ED is an instance of this competition, except that the prior is legitimate
evidence rather than a distractor: the goal is to rebalance the two routes,
not to silence one. 
To our knowledge, ours is the first mechanistic analysis of how LLMs perform ED.

%% file: sections/methodology.tex
\subsection{Task Definition}

Entity disambiguation (ED) consists of linking a target mention
$m$ in a text document $T$ to its referent $e^* \in E$, where
$E = \{e_1, \dots, e_n\}$ is the set of entities in a knowledge
base (KB). Each entity $e_i$ is represented by a title $t_i$
and a description $d_i$.

Because a KB may contain millions of entities, ED is typically
approached in two stages~\cite{wuScalableZeroshotEntity2020}:
\emph{candidate generation}, which retrieves a set
$C(m,T) \subseteq E$ of $n_c$ candidate entities, and
\emph{candidate selection}, which selects a prediction
$\hat{e} \in C(m,T)$.
Throughout this work, the KB and candidate-generation procedure
are fixed, and we focus exclusively on candidate selection.

\subsection{Entity Disambiguation Cues}
\label{sec:bayesian}

To motivate the sources of evidence examined in our analysis,
we adopt the perspective of
\citet{hanGenerativeEntityMentionModel2011}.
Let $m$ denote the mention's surface form and $c$ its surrounding
context, with the target surface form masked.
Under the simplifying assumption that $m$ and $c$ are
conditionally independent given the referent $e$, Bayes' rule
gives
\begin{equation*}
\begin{aligned}
P(e \mid m,c)
&\propto
\underbrace{P(e)}_{\text{popularity}}
\quad
\underbrace{P(m \mid e)}_{\text{name}}
\quad
\underbrace{P(c \mid e)}_{\text{context}}
\\
&\propto
\underbrace{P(e \mid m)}_{\text{mention prior}}
\quad
\underbrace{P(c \mid e)}_{\text{context}}.
\end{aligned}
\end{equation*}

This decomposition motivates three types of evidence:
\emph{popularity}, capturing an entity's prior likelihood of
being mentioned; \emph{name compatibility}, capturing how
plausibly the mention's surface form names the entity; and
\emph{context compatibility}, capturing how plausibly the
surrounding text describes a mention of that entity.
Popularity and name evidence jointly determine the
\emph{mention prior}.
A model may weigh these cues in its own way; we call the resulting estimate the model's prior.

\subsection{LLM-based Pointwise Reranking}

We study candidate selection using an LLM-based pointwise
reranker~\cite{zhangQwen3EmbeddingAdvancing2025,haffoudhiLELALLMBasedEntity2026a,haffoudhiWhenDoesReasoning2026}.
For each candidate $e$, the model receives a query consisting
of $T$ with the target mention highlighted, and a candidate
document consisting of the entity's title and description.
The prompt requests a binary judgment of whether the candidate
is the referent of the highlighted mention.

Let $\ell_{\mathrm{yes}}(m,T,e)$ and
$\ell_{\mathrm{no}}(m,T,e)$ denote the logits of the
\texttt{yes} and \texttt{no} answer tokens.
We define the candidate score as
\begin{equation*}
s_\theta(m,T,e)
=
\ell_{\mathrm{yes}}(m,T,e)
-
\ell_{\mathrm{no}}(m,T,e),
\label{eq:reranker_score}
\end{equation*}
where $\theta$ denotes the reranker's parameters.
The normalized probability of \texttt{yes} is $\sigma(s_\theta(m,T,e))$, where $\sigma$ denotes the sigmoid function.

Each candidate is scored independently, and the prediction is
\begin{equation*}
\hat{e}
=
\operatorname*{arg\,max}_{e \in C(m,T)}
s_\theta(m,T,e).
\end{equation*}

\subsection{Operationalizing Disambiguation Cues}
\label{sec:cues}

We associate each mention--candidate pair with scalar
measures of name, context
compatibility, popularity and the mention prior. 

\paragraph{Name compatibility.}
We measure lexical similarity between the mention's surface
form $m$ and the candidate title $t_e$ using
Levenshtein similarity:
\begin{equation*}
\phi_{\mathrm{name}}(m,e)
=
1 -
\frac{\operatorname{Lev}(m,t_e)}
     {\max(|m|,|t_e|)}.
\end{equation*}

\paragraph{Context compatibility.}
We measure semantic similarity between the mention context
$c$ and the candidate description $d_e$ using cosine
similarity:
\begin{equation*}
\phi_{\mathrm{context}}(c,e)
=
\frac{f(c)^\top f(d_e)}
     {\|f(c)\|_2 \, \|f(d_e)\|_2},
\end{equation*}
where $f$ is a fixed text embedding model.

\paragraph{Popularity.}
We use the number of Wikipedia language editions containing
an article for the candidate entity as a proxy for popularity.
Let $L(e)$ denote this count,
\begin{equation*}
\phi_{\mathrm{popularity}}(e)
=
\log(1 + L(e)).
\end{equation*}

\paragraph{Link prior.}
We estimate the mention prior from Wikipedia hyperlink counts.
Let $N(m,e)$ denote the number of links with anchor text $m$
pointing to entity $e$. We define
\begin{equation*}
\phi_{\mathrm{prior}}(m,e)
=
\log \widehat{P}(e \mid m)
=
\log \frac{N(m,e)}
          {\sum_{e' \in E} N(m,e')}.
\end{equation*}

\subsection{Interpretability Methods}
\label{sec:methods}

\paragraph{Transformer components.} We adopt the residual-stream view of the Transformer~\citep{elhage2021mathematical}. At each position, the model maintains a hidden state, the residual stream, which each layer updates additively: the attention block, a sum of attention heads, writes information moved from other positions, and the MLP block writes information computed at the same position. The final residual stream at the last position is projected onto the vocabulary to produce the answer logits.

\begin{figure}
\footnotesize\ttfamily\raggedright
\shared{<|im\_start|>system\\
Judge whether the Document meets the requirements based on the Query and the Instruct provided. [\dots]<|im\_end|>\\
<|im\_start|>user\\
<Instruct>: Given a text with a mention enclosed between the \textquotesingle[\textquotesingle{} and \textquotesingle]\textquotesingle{} characters, [\dots]\\
<Query>:}
\seg{segctx}{\{left context\}}{left}
\seg{segmen}{[}{open}\seg{segmen}{\{mention\}}{mention}\seg{segmen}{]}{close}
\seg{segctx}{\{right context\}}{right}\\[2pt]
\seg{segcand}{<Document>:}{header}
\seg{segcand}{\{title\}}{title}
\seg{segcand}{(}{sep}\seg{segcand}{\{description\}}{description}\\[2pt]
\seg{segtail}{)<|im\_end|>\textbackslash n<|im\_start|>assistant\textbackslash n}{}\\
\seg{segtail}{<think>\textbackslash n\textbackslash n</think>}{tail}%
\seg{seglast}{\textbackslash n\textbackslash n}{last}
\normalfont
\caption{Prompt segments for activation patching. Grey tokens are identical across prompts and are not patched.}
\label{fig:segments}
\vspace{-\baselineskip}
\end{figure}

\paragraph{Activation patching.} To localize where the reranker processes context, we use activation patching \citep{mengLocatingEditingFactual2023,wangInterpretabilityWildCircuit2022a}. Each example pairs a clean prompt $x$ and a corrupted prompt $\tilde{x}$ that share the mention and the candidate $e$ but differ in context, such that the reranker answers yes on $x$ and no on $\tilde{x}$. We run the model on $\tilde{x}$ while replacing the activation of a component $c$ at the positions of a prompt segment $S$ (Figure~\ref{fig:segments}) with its value on $x$. Components range from the residual stream entering each layer to the outputs of attention and MLP blocks and of individual attention heads. Because positions must correspond, we truncate both contexts of a pair to the same number of tokens on each side of the mention. We measure the fraction of the score gap recovered by the patch~\cite{chenAxiomaticCausalInterventions2024},
\[
r(c, S) = \frac{s_\theta^{c,S}(\tilde{x}) - s_\theta(\tilde{x})}{s_\theta(x) - s_\theta(\tilde{x})}.
\]

\paragraph{Attribution patching.}
Patching every attention head at every segment separately is costly, so we first rank heads with attribution patching \citep{syedAttributionPatchingOutperforms2024,nanda2023attribution}, a first-order approximation of $r(h,S)$:
\begin{equation*}
  \hat{r}(h,S) = \frac{\sum_{i \in S} \big(z^{h}_{i}(x) - z^{h}_{i}(\tilde{x})\big)^{\top} \nabla_{z^{h}_{i}} s_\theta(\tilde{x})}{s_\theta(x) - s_\theta(\tilde{x})},
\end{equation*}
where $z^{h}_{i}$ is the output of head $h$ at position $i$; $r$ and $\hat{r}$ are averaged over pairs.
This requires a single forward pass on $x$ and a single forward--backward pass on $\tilde{x}$ per pair to estimate all $\hat{r}(h,S)$.

\paragraph{Attention knockout.} To test whether a destination segment
$D$ depends on reading a source segment $S$, we block attention from $D$ to
$S$~\citep{gevaDissectingRecallFactual2023a}: at the selected layers, the
pre-softmax attention logits from every position in $D$ to every position in
$S$ are set to $-\infty$, in all, or in selected, heads, keeping the model's causal mask. We then compare the scores with and without the block.

%% file: sections/experiments.tex
 \subsection{Experimental Setup}
\label{sec:setup}

\paragraph{Models.}
We evaluate three general-purpose LLMs, \texttt{Qwen3-4B}, \texttt{Qwen3-14B}~\cite{yangQwen3TechnicalReport2025} and \texttt{Llama-3.1-8B-Instruct}~\cite{grattafioriLlama3Herd2024} alongside two pointwise rerankers, \texttt{Qwen3-Reranker-4B} as well as \texttt{Qwen3-Reranker-8B}~\cite{zhangQwen3EmbeddingAdvancing2025}.
We focus on \texttt{Qwen3-Reranker-4B} in the main text and repeat the main analyses on the other models, as well as an ED-fine-tuned variant of the reranker: \texttt{Qwen3-Reranker-4B-ED} (Appendix~\ref{app:replications}).
We use \texttt{embeddinggemma-300m}~\cite{veraEmbeddingGemmaPowerfulLightweight2025} as the fixed embedding model $f$ (Section~\ref{sec:cues}).

\paragraph{Data.} We draw mentions from ZELDA TRAIN~\citep{milichZELDAComprehensiveBenchmark2023}, keeping those with at least two candidates, the gold entity among them, and a description for every candidate.
We retain the top ten candidates of ZELDA's mention-prior-based lists\footnote{A mention whose gold falls outside them (4.6\%) counts as an error for every method.} and up to 1024 words of context centered on the mention.
We sample 10,000 \emph{natural} mentions for the behavioral analyses and 5,000 context pairs, one per surface form, whose two contexts refer to different candidates (Appendix~\ref{app:data}).
Of these, 1,000 are discovery pairs: the reranker ranks the right referent first in both contexts and, after truncation, still answers yes for the patched candidate in its clean context and no in the corrupted one.
The rest are split into 3,000 development and 1,000 test pairs.

\paragraph{Implementation.}
We use \texttt{transformers}\footnote{\url{https://github.com/huggingface/transformers}}
for inference and TransformerLens\footnote{\url{https://github.com/TransformerLensOrg/TransformerLens}}
for activation patching, on an L40S GPU. Prompts are in Appendix~\ref{app:prompts}.
Significance tests are paired bootstraps (95\%).

\subsection{Preliminary Behavioral Analysis}
\label{sec:behavioral}

Before looking inside the model, we ask which cues the reranker relies on and where it fails: we compare it with the cues of Section~\ref{sec:cues}, measure how much of its behavior they explain, and isolate context with pairs that hold every other cue fixed.

\paragraph{ED performance.}
Simple cues nearly match the LLMs (Table~\ref{tab:acc}). The prior alone reaches 73.72\%, and a four-feature logistic regression fitted on in-domain labels performs on par with the zero-shot \texttt{Qwen3-Reranker-4B}. The cue-combination oracle shows that the cues are complementary. This raises the question of how much of the reranker's behavior these cues account for in its predictions.

\begin{table}
  \centering
  \small
  \begin{tabular}{lc}
    \toprule
    \textbf{Method} & \textbf{Accuracy (\%)} \\
    \midrule
    Upper bound (Recall@10) & $95.37 \pm 0.41$ \\
    Random & $24.06 \pm 0.33$ \\
    \midrule
    Name comp. & $60.96 \pm 0.95$ \\
    Context comp. & $50.31 \pm 0.98$ \\
    Popularity & $48.17 \pm 0.97$ \\
    Link Prior & $73.72 \pm 0.86$ \\
    \midrule
    Cue combination (log.\ reg.) & $78.24 \pm 0.81$ \\
    Cue combination (oracle) & $91.90 \pm 0.52$ \\
    \midrule
    \texttt{Qwen3-4B}          & $76.69 \pm 0.83$ \\
    \texttt{Qwen3-Reranker-4B} & $78.33 \pm 0.80$ \\
    \texttt{Qwen3-Reranker-8B} & $79.80 \pm 0.78$ \\
    \texttt{Llama-3.1-8B-Instruct} & $76.90 \pm 0.82$ \\
    \texttt{Qwen3-14B}             & $81.58 \pm 0.76$ \\
    \midrule
    \texttt{Qwen3-Reranker-4B-ED} & $87.78 \pm 0.64 $ \\
  \bottomrule
  \end{tabular}
  \caption{ED accuracy; 95\% confidence intervals. The oracle selects the best cue per mention.}
  \label{tab:acc}
  \vspace{-\baselineskip}
\end{table}

\paragraph{Predictive relevance of cues.}
All models are sensitive to every cue, and the cues jointly account for much of
the reranker's behavior (Appendix~\ref{app:cue_representations}): together they reconstruct its within-mention scores
with $R^2=0.61$ and its top-1 choice in 82.6\% of mentions. Although context is
among the weakest baselines, it contributes the most beyond the other cues;
popularity adds little. All cues are also linearly decodable from the residual
stream.

\begin{figure}
  \centering
  \includegraphics[width=.7\columnwidth]{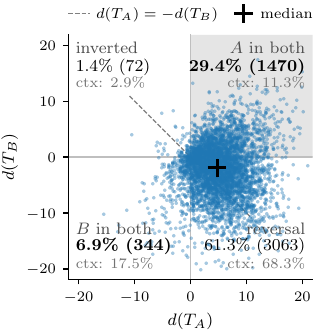}
  \caption{Context sensitivity of \texttt{Qwen3-Reranker-4B} on the context pairs. Grey: context-compatibility.}
  \label{fig:context-pairs}
  \vspace{-\baselineskip}
\end{figure}

\paragraph{Sensitivity to context.}
When only the context changes, the reranker mostly follows it, but its
failures are prior-driven (Figure~\ref{fig:context-pairs}). We compare pairs
of contexts with the same mention and candidate set but different referents,
so all other cues are fixed. For a pair $(T_A, T_B)$, where $T_A$ refers to
the higher-prior entity $A$, let ${d(T) = s_\theta(m, T, A) - s_\theta(m, T, B)}$.
The reranker reverses its preference (${d(T_A) > 0 > d(T_B)}$) less often than
the context-compatibility baseline, which does not favor $A$. Altogether,
these analyses show the reranker uses context, but not how.

\subsection{Information Flow}
\label{sec:flow}

To trace how the context reaches the decision, we patch activations between the two contexts of the discovery pairs (Section~\ref{sec:methods}). We first localize where contextual information is present, by layer and prompt segment, then identify the components that carry it to the final position.

\begin{figure*}
  \centering
  \begin{subfigure}[b]{0.49\textwidth}
    \centering
    \includegraphics[width=\columnwidth]{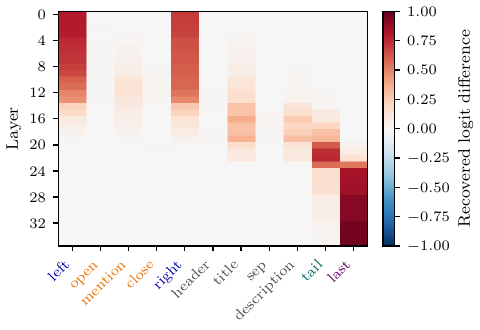}
    \caption{Residual stream.}
    \label{fig:resid-patching-heatmap}
  \end{subfigure}\hfill
  \begin{subfigure}[b]{0.49\textwidth}
    \centering
    \includegraphics[width=\columnwidth]{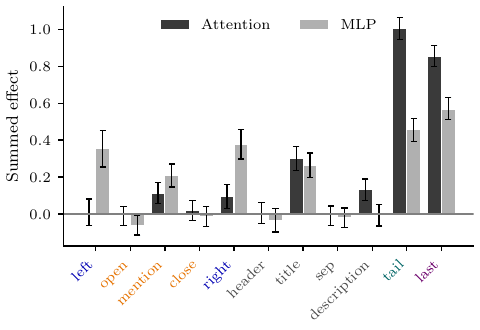}
    \caption{Attention vs.\ MLP outputs, summed over layers $\geq 1$.}
    \label{fig:component-patching}
  \end{subfigure}
  \caption{Activation patching results. Error bars: 95\% CIs.}
  \label{fig:resid-patching}
\end{figure*}

\paragraph{Residual stream.} Residual-stream patching shows contextual influence moving from the context (up to layer 11) to \textit{title} and \textit{description} (layers 12--20), then to \textit{tail} and \textit{last} (Figure~\ref{fig:segments}), where patching recovers 0.83 of the gap at layer 24, rising to 0.97 by the final layer (Figure~\ref{fig:resid-patching-heatmap}). Patching \textit{mention} recovers little (at most 0.15).

\paragraph{Attention vs.\ MLP.} As in processing-and-transfer accounts of
factual recall~\citep{gevaDissectingRecallFactual2023a} and relevance
assessment~\citep{liuHowLargeLanguage2025a}, MLPs here process information
within positions and attention moves it between
them~\citep{elhage2021mathematical}. MLPs recover the most at context
positions, and attention at \textit{description}, \textit{tail} and
\textit{last}, where most MLP recovery follows the attention heads described below
(Figure~\ref{fig:component-patching}; Appendix~\ref{app:block-patching}).

\paragraph{Attention heads.} A few heads carry the last two hops of the flow:
\emph{relay heads} at \textit{tail}, and \emph{readout heads} at \textit{last}.
We screen all heads with attribution patching and verify the top heads with exact
patching: the 17 head--position pairs above 5\% of the gap jointly restore 0.70 of
it (Appendix~\ref{app:attr-heads}). This relay resembles the summarization
motif of~\citet{hollinsworthLanguageModelsLinearly2024}. Readout heads attend
mainly to \textit{tail}, and relay heads to the candidate and \textit{tail};
few read the context directly (Appendix~\ref{app:attn_patterns}). 

\subsection{Context and Mention Routes}
\label{sec:routes}

Patching localizes where context is present, not where it is read.
We test each hop of the flow on the test pairs by blocking attention from selected positions to the context words in every layer~\citep{gevaDissectingRecallFactual2023a}, measuring the \textit{context effect} $d(T_A) - d(T_B)$ and the \textit{prior lean}\footnote{Unequal context fit across the pair explains only 2\% of the lean's
variance. Where it is smallest, the lean still favors the higher-prior entity
in 69\% of pairs (70\% overall).} $d(T_A) + d(T_B)$.

\begin{figure}
  \centering
\begin{tikzpicture}[
  font=\footnotesize,
  seg/.style={draw=#1!60, line width=0.7pt, rounded corners=2pt, fill=#1!6,
    align=center, text=#1!85!black, font=\footnotesize\bfseries,
    minimum height=6mm, minimum width=12mm, inner sep=1.5pt},
  edge/.style={-{Stealth[length=2mm]}, line width=1pt, draw=#1!70,
    shorten >=1.5pt, shorten <=1.5pt},
  route/.style={line width=2.2pt, draw=#1!70},
  pct/.style={font=\scriptsize, text=#1!85!black, inner sep=1pt,
    align=center},
]
  \path (-0.85,-1.12) rectangle (1.44,1.42);

  \node[seg=ctx]  (ctx)   at (0, 1.0)    {Context};
  \node[seg=men]  (men)   at (0,-0.7)    {Mention};
  \node[seg=outc] (desc)  at (2.75, 1.0) {Description};
  \node[seg=outc] (title) at (2.75, 0.0) {Title};
  \node[draw=black!35, dashed, line width=0.5pt, rounded corners=3pt,
    inner xsep=3pt, inner ysep=3pt,
    fit={(title)(desc)(2.75,-0.7)(1.55,0)}] (cand) {};
  \node[font=\scriptsize, text=black!55, anchor=south, inner sep=1pt]
    at (cand.north) {candidate};

  \node[seg=rel, minimum width=9mm] (tail) at (4.7, 0.15) {\textit{tail}};
  \node[seg=rdo, minimum width=9mm] (last) at (6.2, 0.15) {\textit{last}};
  \node[seg=outc] (score) at (6.2,-1.2) {Score};

  \coordinate (cin) at (cand.west |- ctx);
  \draw[route=ctx] (ctx.east) -- node[pct=ctx, above=2pt] {85} (cin);
  \draw[edge=ctx, shorten <=0pt, shorten >=0.75pt]
    (cin) -- node[pct=ctx, above=2pt] {29} (desc.west);
  \draw[edge=ctx, shorten <=0pt]
    (cin) -- node[pct=ctx, midway, below left=-1pt and 0pt] {37}
    ([yshift=1.2mm]title.west);

  \coordinate (min) at (cand.west |- men);
  \draw[route=men] (men.east) -- node[pct=men, below=2pt] {72} (min);
  \draw[edge=men, shorten <=0pt]
    (min) -- node[pct=men, midway, above left=-1pt and 0pt] {56}
    ([yshift=-1.2mm]title.west);

  \draw[-{Stealth[length=1.6mm]}, line width=0.5pt, dashed, draw=ctx!55,
    shorten >=1pt, shorten <=1pt]
    (ctx.south) -- node[pct=ctx, right=1pt] {31} (men.north);

  \draw[edge=rel] (cand.east |- tail) -- node[pct=rel, above=2pt] {76} (tail);
  \node[pct=rel, anchor=north west]
    at ($(cand.east |- tail)+(3pt,-3.2mm)$) {relay\\25 (3)};

  \draw[edge=rdo] (tail) -- (last);
  \node[pct=rdo, anchor=north]
    at ($(tail.east)!0.5!(last.west)+(0,-3.2mm)$) {readout\\12 ($<$1)};

  \draw[edge=outc] (last) -- (score);
\end{tikzpicture}
  \caption{Attention knockouts. The \textcolor{ctx}{context} and the
      \textcolor{men}{mention} are read separately and merge at the candidate.
      Numbers: share (\%) of the median \textcolor{ctx}{context effect} or
      \textcolor{men}{prior lean} lost when an edge is blocked in all heads;
      \textcolor{rel}{relay}, \textcolor{rdo}{readout}: verified heads alone
      (random heads).}
  \label{fig:knockout-graph}
  \vspace{-\baselineskip}
\end{figure}
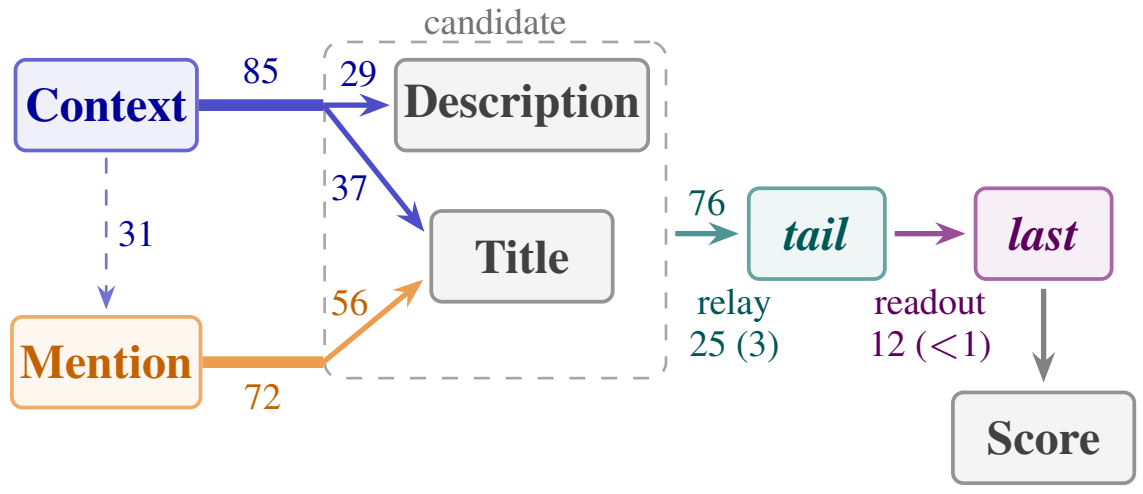

\paragraph{Where context is read.}
The context is read mainly by the candidate in middle layers
(Figure~\ref{fig:knockout-graph}), and blocking this access removes 85\% of
the effect. Title and description each read part of it, and blocking both
matches blocking the whole candidate. \textit{tail} and \textit{last} do not read it directly, as the effect stays intact when they lose
access to it. The mention also reads the preceding context, and the effect
disappears once both mention and candidate lose access. Seven-layer windows
locate this read around layers 10--18 (Figure~\ref{fig:knockout}, left,
Appendix~\ref{app:windows}). Ten heads at the candidate account for 64\% of
the all-head loss, yet the same heads barely matter for reading the mention
(Appendix~\ref{app:windows}). Across all six models, routing \textit{tail}
and \textit{last} through the candidate alone preserves the context effect
and accuracy faithfulness (\citealp[]{wangInterpretabilityWildCircuit2022a};
Appendix~\ref{app:replications}).

\paragraph{Where the prior enters.}
Only the candidate reads the mention, mostly through its title in our prompt.
Blocking the candidate from the mention removes 72\% of the prior lean
(66--95\% lost across all six models, Appendix~\ref{app:replications}).
Blocking the title alone removes 56\%, while blocking the description,
\textit{tail}, or \textit{last} changes nothing (Figure~\ref{fig:knockout-graph}).
The title reads this prior
in the same middle layers as the context, where seven-layer blocking windows peak around
layers 10--16 (Figure~\ref{fig:knockout}, right, Appendix~\ref{app:windows}).
The route originates at the mention itself. Mean-ablating the mention's MLPs
in layers 0--3 changes each candidate's score almost identically to route
blocking ($r=0.97$), whereas the same ablation at the candidate causes
unspecific damage. As in factual
recall~\citep{gevaDissectingRecallFactual2023a}, the mention becomes enriched, with its
representation aligning with its referent's from layer 6 and peaking in
layers 11--13 just as the candidate title reads it (Appendix~\ref{app:enrichment}).

\paragraph{What each route carries.}
The routes carry distinct cues (Table~\ref{tab:routes}). Blocking context access produces changes explained only by context
compatibility ($\Delta R^2=0.25$). Blocking mention access produces changes
that track the prior and name compatibility but leaves the context
effect intact in off-the-shelf rerankers ($\leq$9\% lost, vs.\ 32--80\% in
other models; Table~\ref{tab:rep-routes}, Appendix~\ref{app:replications}). This separation persists across prompt layouts,
the title--description split following their order (Appendix~\ref{app:prompts}).
The routes thus mirror Section~\ref{sec:bayesian}:
one carries the context fit $P(c \mid e)$, the other the mention prior
$P(e \mid m)$.

\begin{table}
\centering
\small
\setlength{\tabcolsep}{4pt}
\begin{tabular}{@{}lcccccc@{}}
\toprule
& & & \multicolumn{4}{c}{$\Delta R^2$ without} \\
\cmidrule(l){4-7}
Blocked & SD & $R^2$ & Link & Name & Ctx. & Pop. \\
\midrule
None (score)                          & 3.59 & 0.53 & 0.09 & 0.04 & 0.22 & 0.00 \\
\midrule
Cand. $\not\rightarrow$ context   & 2.39 & 0.33 & 0.02 & 0.00 & \textbf{0.25} & 0.00 \\
Cand. $\not\rightarrow$ mention   & 2.44 & 0.32 & \textbf{0.10} & \textbf{0.05} & 0.00 & 0.04 \\
\quad Title $\not\rightarrow$ mention & 2.19 & 0.28 & \textbf{0.05} & \textbf{0.08} & 0.00 & 0.02 \\
MLPs 0--3 @ ment.  & 2.37 & 0.30 & \textbf{0.09} & \textbf{0.05} & 0.00 & 0.04 \\
\bottomrule
\end{tabular}
\caption{Per candidate, the change in score when
attention is blocked or MLPs mean-ablated, regressed on the cues.
Score changes and cues are centered within each context; SD: standard deviation of the change within a context (logits); 95\% CIs are within $\pm 0.03$.}
\label{tab:routes}
\vspace{-\baselineskip}
\end{table}

\paragraph{A shared match direction.}
Both routes merge onto a single direction before layers 24--35 write the score
at \textit{last} (Appendix~\ref{app:dla}). Estimated on discovery pairs as the
mean context-induced change in the residual stream, this \emph{match direction}
alone recovers much of the full patching effect at \textit{tail} and
\textit{last}. A single direction trained with distributed alignment search
\citep[DAS;][]{geigerFindingAlignmentsInterpretable2024} at the same positions
is cleaner still: patching only each candidate's projection onto it restores
90\% of the prior lean lost to the mention cut and 79\% of the context effect
lost to the context cut, close to the full residual stream, while its
complement restores none (Table~\ref{tab:rescue},
Appendix~\ref{app:direction}). Conversely, replacing each candidate's
projection on the match direction with its mean over prompts removes both
effects and drops pair accuracy from 62.0\% to 32.6\%, and benchmark
accuracy by 11--38 points
(Appendix~\ref{app:direction}).

\paragraph{Reading the decision earlier.}
By layer 24, patching at \textit{last} recovers 0.83 of the score gap. A linear readout~\citep{belroseElicitingLatentPredictions2025,xinEarlyExitingBERT2020} fitted there on the development pairs reaches 71.6\% accuracy on the test pairs, close to the final-layer readout (72.1\%) and above the native score (62.0\%). Skipping the last 12 blocks increases candidate-scoring throughput by $1.5\times$ (Appendix~\ref{app:behavior}).

\subsection{Rebalancing the Mention Prior}

Since each cue enters through its own route, blocking a route measures that
cue's contribution to the score. We use this to explain, detect and correct
the reranker's prior-driven errors without retraining.

\paragraph{Why the reranker errs.}
When the higher-prior entity is
wrong, the context read lowers its score by 3.0 logits in correct
predictions but only by 0.2 in errors. Tracking the gold entity's
margin over its strongest rival, a weaker context contribution
identifies errors (AUROC 0.84), as does a
mention contribution favoring the rival (AUROC 0.71).

\paragraph{Swapping the name.}
Holding context fixed, we replace the mention with another anchor text
for the same candidates. Accuracy is 80--83\% when the new name's link
prior strongly favors the referent and 21--26\% when it strongly favors
the rival (Table~\ref{tab:alias}, Appendix~\ref{app:alias}). To test
whether the name acts as an additive offset (Section~\ref{sec:bayesian}),
we make the same swap in both contexts. The shift in $s_A-s_B$ shared
across contexts accounts for 88\% of the variance across swaps.
This additivity justifies re-weighting the mention and context routes linearly.

\paragraph{Detecting errors.}
At inference time, we rescore the candidates and track the \emph{original
winner}'s margin over its strongest alternative. We either block the
candidate's attention to the mention at every layer (the \emph{cut}) or
mask the mention in the input. On the pairs, error-identification AUROC
rises from 0.68 with the original margin~\citep{haffoudhiWhenDoesReasoning2026}
to 0.78 with the cut and 0.81 with masking. Across the pairs and both
ShadowLinks subsets (Shadow, Top; \citealp[]{provatorovaRobustnessEvaluationEntity2021}),
the layer-24 readout gives the highest AUROC (Table~\ref{tab:intervention}).

\paragraph{Correcting errors.}
Interpolating the original and masked scores raises pair accuracy from
62.0\% to 70.9\% (Table~\ref{tab:replace}). On AIDA, the interpolated cut
raises accuracy from 48.1\% to 58.9\% when the link prior favors the
wrong entity, but lowers it from 92.6\% to 91.1\% when the prior favors
the referent (Table~\ref{tab:prior_split}, Appendix~\ref{app:behavior}).
We estimate the mention contribution as $r=s-c$, where $s$ is the
original score and $c$ the masked score.\footnote{Within each mention,
$s-c$ correlates with the cut's score change at Pearson $r=0.87$--$0.96$
across benchmarks.} On ambiguous natural mentions, ranking by $r$ alone
gives 50.2\% accuracy, compared with 75.9\% for the Wikipedia link
prior $\hat P(e\mid m)$ (Appendix~\ref{app:replace}).

\begin{table}
\centering\small
\begin{tabular}{lccc}
\toprule
 & Pairs & Shadow & Top \\
\midrule
Margin $s_1 - s_2$                     & 0.68 & 0.72 & 0.72 \\
Top-1 is the prior's choice            & 0.54 & 0.63 & 0.38 \\
Margin of $s - w \log P(e \mid m)$      & 0.70 & 0.75 & 0.70 \\
\addlinespace
\multicolumn{4}{l}{Margin with mention influence reduced:} \\
\quad at the read (cut)                & 0.78 & 0.83 & 0.83 \\
\quad at the input (masked)            & 0.81 & 0.84 & 0.84 \\
\addlinespace
Linear readout (layer 24)              & \textbf{0.85} & \textbf{0.86} & \textbf{0.86} \\
\bottomrule
\end{tabular}
\caption{Error identification (AUROC). All alternatives differ significantly from the original margin.
Accuracies of these and further corrections are in Appendix~\ref{app:behavior}.}
\vspace{-\baselineskip}
\label{tab:intervention}
\end{table}

\paragraph{Re-weighting the routes.}
We keep the reranker frozen and fit separate weights for the masked score
$c$, the mention contribution $r$, and the link prior. 
We rescore each
candidate as
\[
    \tilde s = a\,c + b\,r + g\log\hat P(e\mid m),
\]
with $(a,b,g)$ fitted on development pairs and natural development
mentions. The original score $s=c+r$ weights both components equally.
After fitting, the mention contribution receives a quarter of the
masked-score weight ($b/a=0.25$).

\paragraph{When re-weighting helps.}
Across the ten evaluation sets, including the ZELDA
benchmarks~\citep{milichZELDAComprehensiveBenchmark2023}, adding the link
prior to the original score ($b=a$) gains 1.4 accuracy points on average.
Giving the mention route its own weight gains 3.4 points, with significant
improvements on eight sets and no losses
(Table~\ref{tab:replace}). Instructing the reranker to rely on context
leaves mean accuracy and $b/a$ unchanged (Appendix~\ref{app:behavior}). Re-weighting helps all six models (mean $+0.8$ to $+5.7$,
Table~\ref{tab:replace_models}, Appendix~\ref{app:replace}), and all over-weight the mention route relative to the context ($b/a < 1$, even on natural data alone). On the
natural benchmarks, re-weighting the base reranker recovers 44\% of the
ED fine-tuning gain. As predicted, on Shadow, where link counts are wrong
by construction, the base reranker's mention route already beats them by
3.5 points, and reweighting it gains little ($+0.3$). Reducing the route
instead reaches 44.8\%, where the base and fine-tuned rerankers both score
41.8\% (Table~\ref{tab:corrections}, Appendix~\ref{app:behavior}).

\begin{table}\centering\small\setlength{\tabcolsep}{2.5pt}
\begin{tabular}{lccccc}\toprule
 & \begin{tabular}[b]{@{}c@{}}Re-\\ranker\end{tabular} & \begin{tabular}[b]{@{}c@{}}Context\\prompt\end{tabular} & \begin{tabular}[b]{@{}c@{}}Masked,\\interp.\end{tabular} & \begin{tabular}[b]{@{}c@{}}Fitted\\prior\end{tabular} & \begin{tabular}[b]{@{}c@{}}Route\\re-weighted\end{tabular} \\\midrule
Pairs    & 62.0 & 62.4 & \textbf{70.9}$^\dagger$ & 60.8$^\ddagger$ & 67.8$^{\dagger*}$ \\
Shadow   & 41.8 & 41.5 & \textbf{44.5}$^\dagger$ & 40.5$^\ddagger$ & 42.1 \\
Top      & 59.7 & 61.0$^\dagger$ & 62.3$^\dagger$ & 60.5 & \textbf{65.8}$^{\dagger*}$ \\
Natural  & 78.8 & 78.2 & 75.9$^\ddagger$ & 81.3$^\dagger$ & \textbf{83.5}$^{\dagger*}$ \\
AIDA     & 77.9 & 78.2 & \textbf{80.4}$^\dagger$ & 77.0$^\ddagger$ & 79.2$^{\dagger*}$ \\
WNED     & 75.6 & 75.0$^\ddagger$ & 75.6 & 75.9 & \textbf{77.5}$^{\dagger*}$ \\
CWEB     & 70.0 & 70.0 & 67.5$^\ddagger$ & 72.7$^\dagger$ & \textbf{73.3}$^{\dagger*}$ \\
TWEEKI   & 77.6 & 76.9 & 73.5$^\ddagger$ & \textbf{79.3}$^\dagger$ & \textbf{79.3} \\
Reddit-P & 87.3 & 87.2 & 78.8$^\ddagger$ & \textbf{91.7}$^\dagger$ & \textbf{91.7}$^\dagger$ \\
Reddit-C & 85.6 & 86.1 & 75.2$^\ddagger$ & \textbf{90.9}$^\dagger$ & 90.3$^\dagger$ \\\midrule
Mean $\Delta$ & -- & $0.0$ & $-1.2$ & $+1.4$ & $\mathbf{+3.4}$ \\
\bottomrule\end{tabular}
\caption{Accuracy (\%) on the pairs, ZELDA benchmarks, and natural mentions (Appendix~\ref{app:data}). Context prompt: instructed to rely on the context. Fitted prior: $a\,s+g\log\hat P(e\mid m)$, re-weighted with $b=a$. Masked and re-weighted take two passes. $^\dagger$/$^\ddagger$: significant gain/loss over the original score; $^{*}$: over the fitted prior.}
\label{tab:replace}
\vspace{-\baselineskip}
\end{table}

\subsection{What ED Fine-Tuning Changes}

\paragraph{Where the gain lies.}
ED fine-tuning gains mainly in the mention route.
To test this, we combine the base model's masked score with
the fine-tuned model's mention contribution on the same examples. Across
the nine sets both models share, this recovers 80\% of the
fine-tuning gain (Appendix~\ref{app:replications}). Across all ten sets,
the mention route alone gains 31.7 accuracy points on average after
fine-tuning, compared with 6.4 for the masked score. The fine-tuned route
now beats link counts on every set of ambiguous mentions, by 2.9 to 21.9 points (11.5 on average), so reweighting it
becomes redundant ($+0.8$ points; Appendix~\ref{app:replace}).

\paragraph{How the route changes.}
Fine-tuning changes what the mention route carries. In the name-swap
experiment, its reliance on link statistics beyond string match nearly
doubles (Appendix~\ref{app:alias}). The route also starts carrying the
context: on the fine-tuned model's pairs, it selects the referent in
60.9\% of contexts, above the 50\% ceiling for a context-independent
prior. The gain sits where the candidate reads both routes
(Section~\ref{sec:routes}): transferring blocks 0--9 and the attention of
layers 10--18 to the base model recovers 76\% of it on the pairs and 88\%
on natural mentions, while the blocks that write the score (24--35) recover none, nor do the early MLPs that build the prior (0--3). Fine-tuning changes how the
prior is read, not how it is built (Appendix~\ref{app:replications}).

%% file: sections/conclusion.tex
We show how an LLM reranker reads the context and the mention prior through separate routes that merge into a shared match direction before the decision.
Errors arise when the context fails to suppress a more popular candidate. 
Removing the mention route exposes and corrects such errors but costs accuracy elsewhere. This route carries the model’s prior, less accurate than corpus statistics yet overweighted in the decision. We reweight it with link counts without retraining.
ED fine-tuning gains mainly in this route, which then beats link counts, and the decision can be read out before the final layers. The flow recurs across models, while prompt layout and fine-tuning change the roles of its components. More generally, where a model's parametric prior is legitimate evidence, separating it from in-context evidence shows which component to rebalance, rather than silence. Future work could extend this analysis to listwise and reasoning-based candidate selection, or to different ED settings.

%% file: sections/limitations.tex
\paragraph{Task and data.}
We study pointwise \textit{yes}/\textit{no} reranking with a fixed candidate
generator and a title and description for each candidate. We trace the
score of one candidate at a time. Whether the same route carries evidence
when candidates appear together in a listwise prompt or when the model
generates intermediate reasoning remains open. Our discovery data come
from English Wikipedia. ShadowLinks and the ZELDA benchmarks extend the
behavioral evaluation to news, web and social-media text, within English
entity disambiguation.

\paragraph{Discovery pairs.}
We identify heads and estimate the match direction on pairs for which the
reranker selects the correct referent in both contexts and the patched
candidate's answer still flips after length alignment. As is standard, this selection
gives score changes to trace and favors cases of successful context
use. We test the routes on held-out surface forms.
Among test pairs that fail the criterion, blocking the
candidate's access to the context removes 84\% of the context effect,
and blocking its access to the mention removes 71\% of the lean.

\paragraph{Variation across models and prompts.}
The information flow from context through the candidate and trailing prompt tokens
to the final position recurs across the six 4--14B models we examine
from the Qwen and Llama families. Its implementation varies within
this set. Context reaches the final position earlier in Llama, and
in the instruction-tuned and ED-fine-tuned models the mention route also
carries contextual information. Prompt order also matters: placing the
description before the title shifts most of the context reading to
the description.

\paragraph{Scope of the practical results.}
Removing the mention route gains where the prior is wrong and costs accuracy where it is right.
Reweighting it avoids this trade-off but requires a corpus prior; we use Wikipedia link counts, which are not available for every domain.
The fitted weights and the early readout use labels from development data, and the readout's reported 1.5$\times$ speedup measures candidate-scoring throughput for \texttt{Qwen3-Reranker-4B} on one L40S GPU.

%% file: sections/appendices.tex
\section{Data and Splits}
\label{app:data}

\begin{table}
\centering
\small
\setlength{\tabcolsep}{2pt}
\begin{tabular}{@{}llr@{}}
\toprule
Set & Selection & Size \\
\midrule
Natural & random mentions of the pool & 10{,}000 \\
\quad Natural test & random sample & 1{,}000 \\
\quad Natural dev & second sample & 891 \\
Context pairs & one per surface form & 5{,}000 \\
\quad Discovery & solved, clean referent flips & 1{,}000 \\
\quad Dev / test & remaining, unfiltered & 3{,}000 / 1{,}000 \\
\midrule
ShadowLinks & Shadow / Top & 904 / 904 \\
AIDA-B & all & 4{,}485 \\
WNED-Wiki & all & 6{,}698 \\
CWEB & all & 10{,}971 \\
TWEEKI & all & 860 \\
Reddit & posts / comments & 703 / 638 \\
\bottomrule
\end{tabular}
\caption{Data populations.}
\label{tab:data}
\end{table}

Data populations are listed in Table~\ref{tab:data}.
In a discovery pair, the reranker's top candidate is the referent in both full contexts, which implies $d(T_A) > 0 > d(T_B)$. The patched candidate $e$ is the referent of the clean context, and must satisfy $s_\theta(x) > 0 > s_\theta(\tilde{x})$; when both orderings qualify, we keep the one with the larger $\min(s_\theta(x), -s_\theta(\tilde{x}))$. We re-score $e$ on the truncated contexts and keep pairs that still flip.
Since discovery takes most of the pairs the reranker solves, the remaining pairs are harder.
Heads, the match direction and layer ranges are selected on the discovery pairs. All other settings and probes are fitted on development pairs. Each surface form contributes a single pair, so test and discovery pairs share no surface form. Test pairs are not filtered on behavior.
The interventions are evaluated on all 1{,}000 test pairs, the natural test mentions and the benchmarks of the ZELDA suite.

\section{Prompts}
\label{app:prompt}

Figure~\ref{fig:prompt} shows the candidate reranking prompt used for the general-purpose models. For \texttt{Qwen3-Reranker-4B} and \texttt{Qwen3-Reranker-8B}, we instead use the native prompt format (Figure~\ref{fig:prompt-qwen3}).

\begin{figure}[t]
\begin{tcolorbox}[colback=gray!5, colframe=gray!60, boxrule=0.5pt, left=4pt, right=4pt, top=2pt, bottom=2pt]
\textbf{System}
\begin{Verbatim}[breaklines=true, breakautoindent=false, breakindent=0pt, breaksymbolleft={}, breaksymbolindentleft=0pt, fontsize=\footnotesize]
You are an entity disambiguation reranker.
Given a context containing a marked mention (enclosed between the '[' and ']' characters) and a candidate entity, consisting of a title and description, determine whether the candidate entity is the entity referred to by the mention in context.
Answer only "Yes" or "No".
\end{Verbatim}
\textbf{User}
\begin{Verbatim}[breaklines=true, breakautoindent=false, breakindent=0pt, breaksymbolleft={}, breaksymbolindentleft=0pt, fontsize=\footnotesize, commandchars=\\\{\}]
Context:
\ph{left context} [\ph{mention}] \ph{right context}

Candidate entity:
\ph{title}: \ph{description}
\end{Verbatim}
\end{tcolorbox}
\caption{Candidate reranking prompt.}
\label{fig:prompt}
\end{figure}

\begin{figure}[t]
\begin{tcolorbox}[colback=gray!5, colframe=gray!60, boxrule=0.5pt, left=4pt, right=4pt, top=2pt, bottom=2pt]
\textbf{System}
\begin{Verbatim}[breaklines=true, breakautoindent=false, breakindent=0pt, breaksymbolleft={}, breaksymbolindentleft=0pt, fontsize=\footnotesize]
Judge whether the Document meets the requirements based on the Query and the Instruct provided. Note that the answer can only be "yes" or "no".
\end{Verbatim}
\textbf{User}
\begin{Verbatim}[breaklines=true, breakautoindent=false, breakindent=0pt, breaksymbolleft={}, breaksymbolindentleft=0pt, fontsize=\footnotesize, commandchars=\\\{\}]
<Instruct>: Given a text with a mention enclosed between the '[' and ']' characters, retrieve relevant entities that the mention refers to.
<Query>: \ph{left context} [\ph{mention}] \ph{right context}
<Document>: \ph{title} (\ph{description})
\end{Verbatim}
\textbf{Assistant}
\begin{Verbatim}[breaklines=true, breakautoindent=false, breakindent=0pt, breaksymbolleft={}, breaksymbolindentleft=0pt, fontsize=\footnotesize]
<think>

</think>

\end{Verbatim}
\end{tcolorbox}
\caption{Candidate reranking prompt for Qwen3-Reranker-*B. The assistant turn is prefilled with an empty reasoning block.}
\label{fig:prompt-qwen3}
\vspace{-\baselineskip}
\end{figure}

\paragraph{Robustness to the prompt.}
\label{app:prompts}
We repeat the core knockouts on the test pairs with three variants of the native prompt: a rephrased \texttt{<Instruct>}, the description placed before the title, and the mention listed after an unmarked context (Table~\ref{tab:prompts}).
In every variant, blocking the candidate from the context or from the mention removes most of the context effect or of the prior lean, and the two routes carry the same cues as in Table~\ref{tab:routes}.
In the listed layout, the candidate reads the name from either copy: blocking one alone removes at most 35\% of the lean, blocking both 73\%, all of it through the title.
Which part of the candidate reads follows the prompt order: with the description first, it reads most of the context (66\% of the effect lost vs.\ 6\% for the title) and more of the mention than the title does (26\% vs.\ 3\%; each part can stand in for the other, the whole candidate 77\%).
The routes also stay largely separate under the general-purpose prompt of
Figure~\ref{fig:prompt}: blocking the candidate from the mention removes only 13\% of
the context effect.

\begin{table}
\centering
\small
\begin{tabular}{lcc}
\toprule
Prompt & Context effect lost & Prior lean lost \\
\midrule
Native            & 85 {\scriptsize[82, 87]} & 72 {\scriptsize[61, 84]} \\
Rephrased instr.  & 85 {\scriptsize[82, 89]} & 75 {\scriptsize[59, 84]} \\
Description first & 86 {\scriptsize[83, 88]} & 77 {\scriptsize[61, 92]} \\
Listed mention    & 81 {\scriptsize[78, 84]} & 73$^\ast$ {\scriptsize[62, 84]} \\
General-purpose & 91 [88, 93] & 77 [65, 93] \\
\bottomrule
\end{tabular}
\caption{Share (\%) of the median context effect (prior lean) lost when the candidate is blocked from the context (mention) on the test pairs; 95\% CIs. $^\ast$Both instances of the mention blocked.}
\label{tab:prompts}
\vspace{-\baselineskip}
\end{table}

\section{Model Replications}
\label{app:replications}

We repeat the main analyses on the larger \texttt{Qwen3-Reranker-8B} variant, on the instruction-tuned \texttt{Qwen3-4B}, \texttt{Qwen3-14B} and \texttt{Llama-3.1-8B-Instruct} LLMs, and on \texttt{Qwen3-Reranker-4B} fine-tuned for ED.
The 5,000 context pairs are shared; discovery, dev and test pairs are rebuilt from each model's own scores as in Appendix~\ref{app:data}.
\texttt{Qwen3-4B}, \texttt{Qwen3-14B} and \texttt{Llama-3.1-8B-Instruct} use the prompt of Figure~\ref{fig:prompt}.
\texttt{Qwen3-Reranker-4B-ED} is trained with LoRA ($r=128$, one epoch) on 10,000 ZELDA train mentions, with the gold entity as positive and the other candidates as negatives; the prompt and the \textit{yes}/\textit{no} readout are those of \texttt{Qwen3-Reranker-4B}, and every Wikipedia page used by our evaluation is excluded from training.

\paragraph{Context sensitivity.}
All models follow the context in most pairs, and their failures favor the higher-prior entity 3--6 times as often as the other (Table~\ref{tab:rep-context}).
The three models without reranking training lean less toward the prior relative to the context effect, and so does \texttt{Qwen3-Reranker-4B-ED}, whose context effect grows more than its lean.

\begin{table}
\centering
\small
\setlength{\tabcolsep}{3pt}
\begin{tabular}{@{}lccccc@{}}
\toprule
Model & Rev. & $A$ both & $B$ both & Inv. & Lean / eff. \\
\midrule
\texttt{Qwen3-Reranker-4B} & 61.3 & 29.4 & 6.9 & 1.4 & 0.36 \\
\texttt{Qwen3-Reranker-8B} & 63.6 & 28.0 & 5.5 & 1.4 & 0.37 \\
R-4B-ED                    & 71.2 & 23.8 & 4.0 & 0.5 & 0.18 \\
\texttt{Qwen3-4B}          & 64.9 & 24.7 & 6.9 & 2.5 & 0.18 \\
\texttt{Llama-3.1-8B}      & 67.1 & 22.5 & 6.6 & 1.8 & 0.22 \\
\texttt{Qwen3-14B}         & 70.1 & 22.1 & 5.7 & 1.3 & 0.18 \\
\midrule
Context comp.              & 68.3 & 11.3 & 17.5 & 2.9 & -- \\
\bottomrule
\end{tabular}
\caption{Quadrants of Figure~\ref{fig:context-pairs} (\%) on the 5,000 context pairs. Lean / eff.: median prior lean $d(T_A) + d(T_B)$ over median context effect $d(T_A) - d(T_B)$.}
\label{tab:rep-context}
\vspace{-\baselineskip}
\end{table}

\begin{figure*}
\centering
\includegraphics[width=0.8\textwidth]{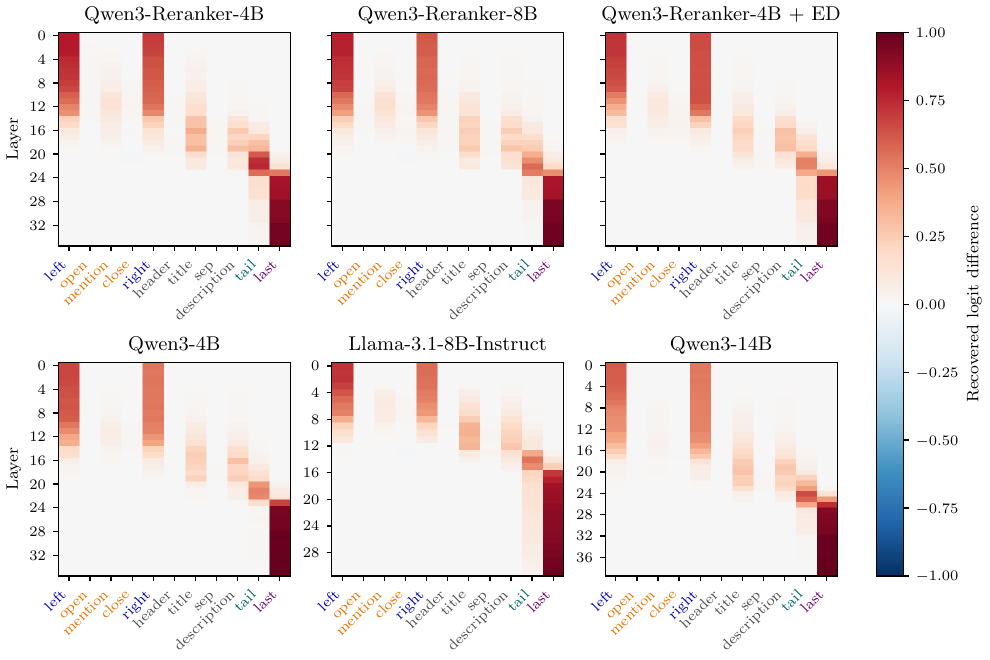}
\caption{Residual-stream patching per model, as in Figure~\ref{fig:resid-patching-heatmap}.}
\label{fig:rep-patching}
\vspace{-\baselineskip}
\end{figure*}

\paragraph{Information flow.}
Residual-stream patching on each model's discovery pairs shows the same flow in all models (Figure~\ref{fig:rep-patching}): the context positions, then \textit{title} and \textit{description}, then \textit{tail} and \textit{last}, which fully recovers the gap by the final layer.
\texttt{Llama-3.1-8B-Instruct} goes through the same stages earlier in its layers: \textit{last} recovers 0.84 of the gap at layer~18, against 0.82-0.95 at layer~24 in the 36-layer Qwen3 models.
ED fine-tuning keeps the reranker's layers, but \textit{tail} recovers less of the gap (0.50 at layer~21, against 0.75 at layer~22).
Scale preserves the flow: in \texttt{Qwen3-14B} (40 layers; 881 discovery pairs still flip after alignment), the context positions carry the signal until layer~14, \textit{title} and \textit{description} peak at layer~20 and \textit{tail} at layer~24, and \textit{last} recovers 0.93 of the gap at layer~28, at the same relative depth as in the 4B models; the mention never carries more than 0.04 of it.

\paragraph{Routes.}
Knockouts on each model's test pairs locate the same reads (Table~\ref{tab:rep-routes}): the candidate reads the context, which \textit{tail} and \textit{last} do not read directly; \textit{tail} reads the candidate; the title, more than the description, reads the mention, and no later position does.
In both off-the-shelf rerankers, cutting the candidate from the mention leaves the context effect intact; in \texttt{Llama-3.1-8B-Instruct}, \texttt{Qwen3-4B}, \texttt{Qwen3-14B} and \texttt{Qwen3-Reranker-4B-ED}, it also removes 32\%, 80\%, 68\% and 37\% of it, and context compatibility explains part of the route ($\Delta R^2$ 0.05, 0.09, 0.15 and 0.12, against $\le$ 0.01).
These reads suffice in every model: blocking every other read of \textit{tail} and \textit{last} keeps 91--105\% of the context effect and 94--103\% accuracy faithfulness.
A few heads carry the last two hops: those above 5\% of the gap jointly restore 0.63--0.81 of it in every model but \texttt{Qwen3-Reranker-4B-ED} and \texttt{Qwen3-14B}, which spread the effect over more heads (the 30 and 41 heads above 2\% restore 0.74 and 0.85).
Within their layers, the heads above 2\% alone keep 29--57\% of the context effect, against at most 11\% for random heads.
The 4--8B Qwen3 models share head indices (e.g.\ L19H17 at \textit{tail}, L23H25 at \textit{last}).

\begin{table*}
\centering
\small
\setlength{\tabcolsep}{2.5pt}
\begin{tabular}{@{}lcccccc@{}}
\toprule
 & R-4B & R-8B & R-4B-ED & Q-4B & L-8B & Q-14B \\
\midrule
\multicolumn{7}{@{}l}{\textit{Context effect lost (\%)}} \\
Cand.\ $\not\to$ ctx.        & 85 & 74 & 77 & 95 & 92 & 89 \\
\textit{tail} $\not\to$ cand. & 76 & 66 & 59 & 69 & 63 & 82 \\
\textit{end} $\not\to$ ctx.  & $-2$ & 8 & 1 & 2 & $-4$ & $-1$ \\
Cand.\ $\not\to$ ment.       & $-6$ & 9 & 37 & 80 & 32 & 68 \\
\midrule
\multicolumn{7}{@{}l}{\textit{Prior lean lost (\%)}} \\
Cand.\ $\not\to$ ment.       & 72 & 75 & 66 & 95 & 78 & 92 \\
Title $\not\to$ ment.        & 56 & 63 & 43 & 87 & 69 & 78 \\
Descr.\ $\not\to$ ment.      & $-2$ & 7 & 16 & 6 & 0 & 6 \\
\midrule
\multicolumn{7}{@{}l}{\textit{Circuit alone (kept, \%)}} \\
Context effect               & 102 & 91 & 99 & 101 & 100 & 105 \\
Accuracy faithfulness        & 103 & 96 & 99 & 97 & 94 & 95 \\
Heads $\geq$ 2\%: effect     & 57 (6) & 55 (8) & 53 (11) & 35 (6) & 33 ($-1$) & 29 (2) \\
Heads $\geq$ 2\%: faithf.    & 98 (49) & 98 (67) & 100 (92) & 104 (64) & 71 ($-7$) & 92 (31) \\
\midrule
Ment.\ route $\Delta R^2$ ctx. & 0.00 & 0.01 & 0.12 & 0.09 & 0.05 & 0.15 \\
Heads $\geq$ 5\% (restored)  & 17 (.70) & 13 (.63) & 6 (.29) & 10 (.71) & 22 (.81) & 13 (.53) \\
\bottomrule
\end{tabular}
\caption{Knockouts, circuit sufficiency, route regressions and head patching per model. Circuit alone: \textit{tail} and \textit{last} read only candidate$\to$\textit{tail}$\to$\textit{last}; faithfulness: (accuracy $-$ severed) / (intact $-$ severed). Heads $\geq$ 2\%: both hops only through the heads above 2\% of the gap, within their layers; in parentheses, as many random heads per layer (mean of three draws). R: \texttt{Qwen3-Reranker}, R-4B-ED: R-4B fine-tuned for ED, Q: \texttt{Qwen3}, L: \texttt{Llama-3.1-Instruct}; \textit{end}: \textit{tail} and \textit{last}. 95\% CIs within $\pm 8$ points for the context effect and the circuit, $\pm 20$ for the lean.}
\label{tab:rep-routes}
\vspace{-\baselineskip}
\end{table*}

\paragraph{What fine-tuning changes.}
Decomposing the score, $s=c+r$ with $c$ the score with the mention masked, locates the fine-tuning gain in the mention route (Table~\ref{tab:ft_routes}). Selecting candidates by $r$ alone, accuracy rises by 18--40 points on every benchmark (31.7 on average), against 6.4 for $c$. On ambiguous mentions the fine-tuned route beats the link prior everywhere (Table~\ref{tab:route_prior}), and what it encodes changes: controlling for each other, its within-mention rank correlation with name compatibility exceeds that with the log prior before fine-tuning and falls below it after. The route also starts to read the context: alone, it resolves 60.9\% of the pairs, where any context-free prior is capped at 50\%, in line with the 37\% of the context effect lost when the candidate is cut from the mention.
Crossing the two checkpoints' scores on identical examples, the base context score plus the fine-tuned route reaches 77.5\% on average over the nine benchmarks of Table~\ref{tab:ft_routes} other than the pairs, against 71.6\% for the base model and 78.9\% for the fine-tuned one: the fine-tuned route alone carries 80\% of the gain. The fine-tuned context score plus the base route reaches 72.9\%. Rescaling each component to the other model's scale leaves these unchanged.

\begin{table}[t]
\centering\small\setlength{\tabcolsep}{3pt}
\begin{tabular}{lccc}
\toprule
 & Score $s$ & Masked $c$ & Route $r$ \\
\midrule
Pairs    & 62.0 $\to$ 74.3 & 70.3 $\to$ 80.0 & 26.9 $\to$ 60.9 \\
Shadow   & 49.0 $\to$ 49.0 & 51.2 $\to$ 53.8 & 16.7 $\to$ 34.7 \\
Top      & 66.6 $\to$ 70.8 & 69.3 $\to$ 71.1 & 22.9 $\to$ 55.1 \\
Natural  & 78.8 $\to$ 87.3 & 70.6 $\to$ 79.2 & 50.2 $\to$ 80.4 \\
AIDA     & 73.9 $\to$ 83.6 & 75.4 $\to$ 78.9 & 39.4 $\to$ 77.9 \\
WNED     & 66.1 $\to$ 78.6 & 62.8 $\to$ 72.1 & 32.9 $\to$ 73.1 \\
CWEB     & 64.7 $\to$ 70.9 & 58.3 $\to$ 61.3 & 33.5 $\to$ 67.7 \\
TWEEKI   & 74.4 $\to$ 79.8 & 57.9 $\to$ 61.5 & 57.6 $\to$ 76.3 \\
Reddit-P & 86.0 $\to$ 95.4 & 65.7 $\to$ 74.9 & 57.5 $\to$ 94.2 \\
Reddit-C & 84.5 $\to$ 94.4 & 58.7 $\to$ 71.9 & 59.1 $\to$ 93.9 \\
\midrule
Mean $\Delta$ & $+7.8$ & $+6.4$ & $\mathbf{+31.7}$ \\
\bottomrule
\end{tabular}
\caption{Accuracy (\%) of \texttt{Qwen3-Reranker-4B} $\to$ its ED-fine-tuned variant when candidates are selected by the full score, the score with the mention masked, or the mention route $r=s-c$ alone, on mentions with at least two candidates, the gold among them. Pairs are each model's own test pairs.}
\label{tab:ft_routes}
\end{table}

\paragraph{Where fine-tuning acts.}
LoRA adapts every linear projection, so copying a module's merged weights from one checkpoint into the other switches its update on or off exactly. We chose eight groups of modules on development data and tested them once on the 1,000 test pairs and the 1,000 natural test mentions (Table~\ref{tab:ft_transfer}). Moved into the base reranker, the attention of layers 10--18, where the candidate reads the context and the mention, recovers 6.9 of the 13.1-point gain on the pairs and 4.4 of 8.4 on natural mentions, 4.5 and 2.9 points more than the attention of layers 0--8, and raises the mention route's accuracy by 10.7 and 12.9 points. With blocks 0--9, it recovers 76\% and 88\% of the gain. The blocks that write the score (24--35) recover nothing, and fine-tuning changed them least (relative weight change 0.27\%, against 0.38--0.46\% for the other groups); neither do the early MLPs that build the mention's prior (layers 0--3). Reverting any single group in the fine-tuned model costs at most 2.7 points, and reverting blocks 0--9 and the attention of layers 10--18 costs 5.0 and 2.9: the update is spread over the layers that read, which partly stand in for one another.

\begin{table}
\centering\small\setlength{\tabcolsep}{4pt}
\begin{tabular}{lcccc}
\toprule
 & \multicolumn{2}{c}{FT $\to$ base} & \multicolumn{2}{c}{Base $\to$ FT} \\
\cmidrule(lr){2-3}\cmidrule(lr){4-5}
Weights moved & Pairs & Natural & Pairs & Natural \\
\midrule
Attention 10--18          & \textbf{6.9}$^\dagger$ & \textbf{4.4}$^\dagger$ & 1.9$^\dagger$ & 0.2 \\
\quad Attention 0--8      & 2.5$^\dagger$  & 1.5$^\dagger$  & $-$0.4 & 0.2 \\
MLP 0--3                  & 0.8            & 0.2            & $-$0.2 & 0.0 \\
\quad MLP 16--19          & 2.5$^\dagger$  & 1.1$^\dagger$  & 0.5    & 0.0 \\
Blocks 0--9               & 6.4$^\dagger$  & 4.0$^\dagger$  & 1.2$^\dagger$ & 0.9 \\
Blocks 0--11              & 8.5$^\dagger$  & 5.5$^\dagger$  & 2.7$^\dagger$ & 1.6$^\dagger$ \\
Blocks 24--35             & \textbf{0.0}   & \textbf{0.1}   & $-$0.2 & 0.1 \\
Blocks 0--9 + attn.\ 10--18 & 10.0$^\dagger$ & 7.4$^\dagger$ & 5.0$^\dagger$ & 2.9$^\dagger$ \\
\midrule
All (fine-tuning gain)    & 13.1$^\dagger$ & 8.4$^\dagger$  & 13.1$^\dagger$ & 8.4$^\dagger$ \\
\bottomrule
\end{tabular}
\caption{Weight transfers between the base \texttt{Qwen3-Reranker-4B} and its ED-fine-tuned variant: accuracy gained (FT $\to$ base) or lost (base $\to$ FT), in points, when the fine-tuned (base) weights of the listed modules replace the host's. Indented rows are location controls with the same module type and count.}
\label{tab:ft_transfer}
\vspace{-\baselineskip}
\end{table}

\section{Cues}
\label{app:cue_representations}

\begin{figure}[t]
  \centering
  \includegraphics[width=\linewidth]{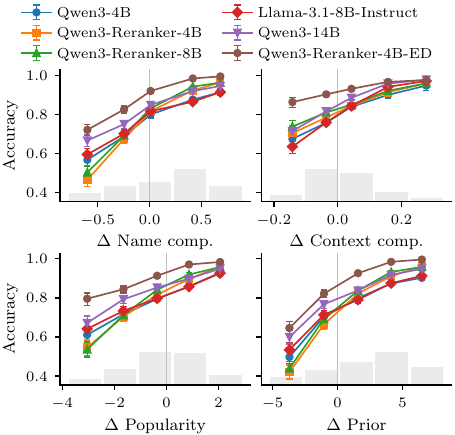}
  \caption{ED accuracy stratified by cue margin, $\Delta_k = \phi_k(e^*) -
  \max_{e \in C \setminus \{e^*\}} \phi_k(e)$. Gray bars show the distribution of cue margins.}
  \label{fig:cue-accuracy}
\end{figure}

\begin{figure}[t]
  \centering
  \includegraphics[width=\columnwidth]{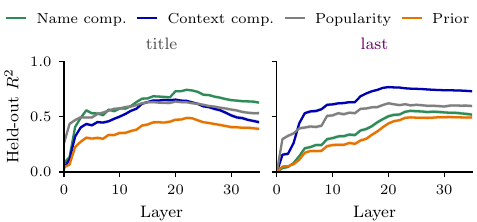}
  \caption{$R^2$ of linear probes recovering each cue from the segment-mean residual stream, by layer.}
  \label{fig:probe_cues}
\end{figure}

All models are sensitive to every cue: accuracy rises monotonically with the gold entity's margin over its strongest distractor on each (Figure~\ref{fig:cue-accuracy}). Regressed on the cues, the reranker's within-mention scores give the reconstruction of Table~\ref{tab:cue-reconstruction}. Linear probes recover every cue from the residual stream, at the candidate from early layers and at the last position (Figure~\ref{fig:probe_cues}).

\begin{table}
  \centering
  \footnotesize
  \begin{tabular}{lcccc}
    \toprule
    & \multicolumn{2}{c}{\textbf{Cue alone}} & \multicolumn{2}{c}{\textbf{Unique}} \\
    \cmidrule(lr){2-3}\cmidrule(lr){4-5}
    \textbf{Cue} & $R^2$ & Agr.\ (\%) & $\Delta R^2$ & $\Delta$Agr. \\
    \midrule
    Prior      & 0.43 & 75.1 & 0.06 & 4.1 \\
    Name       & 0.34 & 65.6 & 0.02 & 1.4 \\
    Context    & 0.27 & 51.3 & \textbf{0.11} & \textbf{5.2} \\
    Popularity & 0.08 & 53.5 & 0.00 & 0.1 \\
    \midrule
    All cues   & 0.61 & 82.6 & -- & -- \\
    \bottomrule
  \end{tabular}
  \caption{Reconstruction of \texttt{Qwen3-Reranker-4B}'s within-mention scores (centered over each mention's candidates) and top-1 choices (agreement) from the cues, $\Delta$: drop when the cue is removed.
    95\% CIs are within $\pm 0.01$ ($R^2$) and $\pm 1.2$~pp (agreement).}
  \label{tab:cue-reconstruction}
  \vspace{-\baselineskip}
\end{table}

\section{Patching Details}
\label{app:block-patching}

\begin{figure*}
  \centering
  \begin{subfigure}[b]{0.49\textwidth}
    \centering
    \includegraphics[width=\columnwidth]{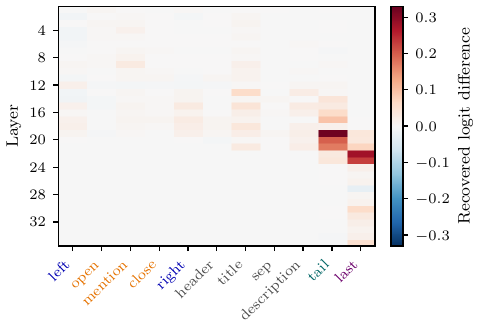}
    \caption{Attention outputs.}
    \label{fig:attn-patching}
  \end{subfigure}\hfill
  \begin{subfigure}[b]{0.49\textwidth}
    \centering
    \includegraphics[width=\columnwidth]{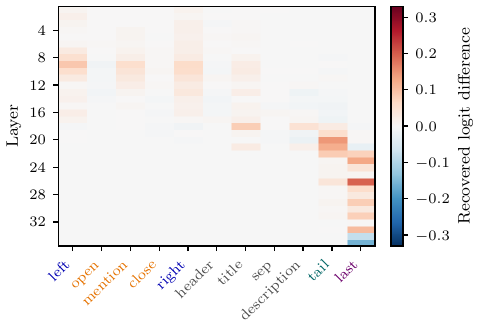}
    \caption{MLP outputs.}
    \label{fig:mlp-patching}
  \end{subfigure}
  \caption{Block activation patching per layer. Layer 0 is omitted.}
  \label{fig:block-patching}
\end{figure*}

\paragraph{Blocks.}
Figure~\ref{fig:block-patching} shows the per-layer effects of patching attention and MLP block outputs.

\begin{figure*}
  \centering
  \includegraphics[width=\textwidth]{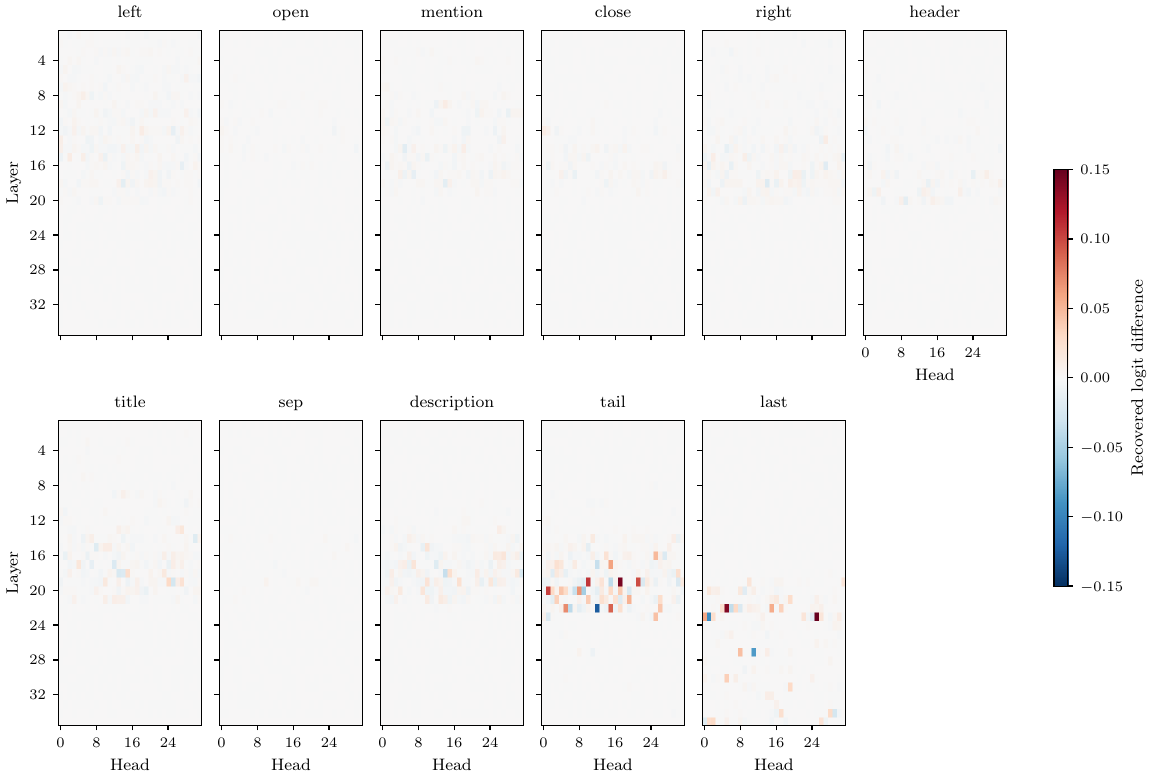}
  \caption{Attribution patching of individual attention heads, per segment
    (layers $\geq 1$).}
  \label{fig:attr-heads}
\end{figure*}

\paragraph{Heads.}
\label{app:attr-heads}
Figure~\ref{fig:attr-heads} shows the attribution patching effect of individual attention heads. We then verify with exact patching. For each threshold, we patch jointly all heads whose attributed effect exceeds that fraction of the gap (Table~\ref{tab:head-thresholds}), and we patch individually heads above 5\% (Table~\ref{tab:heads}). Exact and attributed effects agree closely for every head. Single-head cuts confirm the relay: cutting relay heads from the candidate or readout heads from \textit{tail} weakens the effect; cutting either from the context changes nothing. Knocking out instead of patching, the 60 heads above 2\% suffice within their layers: routing both hops through them alone keeps 98\% of the accuracy faithfulness and 57\% of the context effect, against 49\% and 6\% for random heads in the same layers.

\begin{table*}
  \centering
  \small
  \begin{tabular}{lcccccc}
    \toprule
    & \multicolumn{2}{c}{\textit{tail}} & \multicolumn{2}{c}{\textit{last}} & \multicolumn{2}{c}{Both} \\
    Threshold & Heads & Restored & Heads & Restored & Heads & Restored \\
    \midrule
    5\% & 11 & 0.55 & 6  & 0.34 & 17 & 0.70 \\
    3\% & 22 & 0.64 & 11 & 0.49 & 33 & 0.79 \\
    2\% & 38 & 0.71 & 22 & 0.71 & 60 & 0.87 \\
    1\% & 55 & 0.72 & 34 & 0.81 & 89 & 0.93 \\
    \midrule
    Residual stream & -- & 0.75 & -- & 0.97 & -- & -- \\
    \bottomrule
  \end{tabular}
  \caption{Fraction of the gap restored by jointly patching all heads whose
    absolute attributed effect exceeds the threshold. The last row patches the full
    residual stream at its best layer.}
  \label{tab:head-thresholds}
\end{table*}

\begin{table}
  \centering
  \small
  \begin{tabular}{llcc}
    \toprule
    Segment & Head & Attribution & Exact \\
    \midrule
    \textit{tail} & L19H17 & $+0.14$ & $+0.15$ \\
         & L22H12 & $-0.12$ & $-0.11$ \\
         & L19H10 & $+0.11$ & $+0.11$ \\
         & L20H1  & $+0.10$ & $+0.11$ \\
         & L19H21 & $+0.10$ & $+0.11$ \\
         & L22H15 & $+0.09$ & $+0.09$ \\
         & L22H5  & $+0.07$ & $+0.07$ \\
         & L20H8  & $+0.07$ & $+0.06$ \\
         & L17H15 & $+0.06$ & $+0.06$ \\
         & L21H19 & $+0.05$ & $+0.06$ \\
         & L20H9  & $-0.05$ & $-0.06$ \\
    \midrule
    \textit{last} & L23H25 & $+0.15$ & $+0.17$ \\
         & L22H5  & $+0.14$ & $+0.14$ \\
         & L23H1  & $-0.09$ & $-0.08$ \\
         & L27H11 & $-0.09$ & $-0.08$ \\
         & L23H0  & $+0.06$ & $+0.06$ \\
         & L22H15 & $+0.06$ & $+0.05$ \\
    \bottomrule
  \end{tabular}
  \caption{Heads with an attributed effect above 5\% of the gap: attributed
    vs.\ exact effect.}
  \label{tab:heads}
  \vspace{-\baselineskip}
\end{table}

\begin{figure}[t]
  \centering
  \includegraphics[width=\columnwidth]{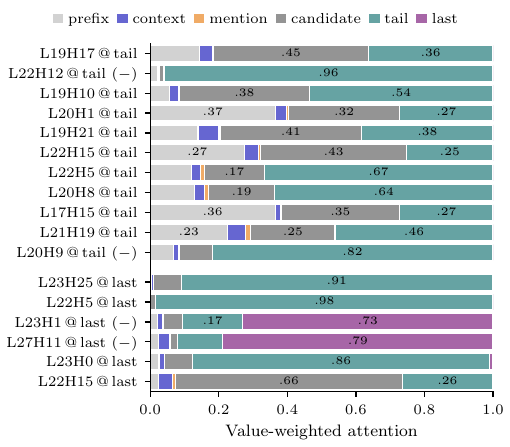}
  \caption{Value-weighted attention of each verified head, by attended
    segment; \textcolor{outc}{candidate} groups \textit{header}, \textit{title}, \textit{sep} and \textit{description}. Heads
    marked $(-)$ push against the clean prediction. The prefix share mostly
    reflects attention sinks~\citep{xiaoEfficientStreamingLanguage2023}.}
  \label{fig:head-attention}
\end{figure}

\paragraph{Attention patterns.}
\label{app:attn_patterns}
To characterize which positions the heads attend to, we weight attention by the norm of each source position's
contribution through the head~\citep{kobayashiAttentionNotOnly2020a}, normalize it, and average over the segment's query positions
(Figure~\ref{fig:head-attention}). Heads with positive effects at
\textit{last} attend predominantly to \textit{tail}, except for L22H15, while those at \textit{tail} attend mainly to the candidate and \textit{tail}.
Direct attention to context positions is limited in these heads, consistent
with their receiving contextual information primarily through intervening
representations, with \textit{tail} acting as a relay. Heads with negative effects predominantly attend within their own segment.

\begin{figure}[t]
\centering
\includegraphics[width=\columnwidth]{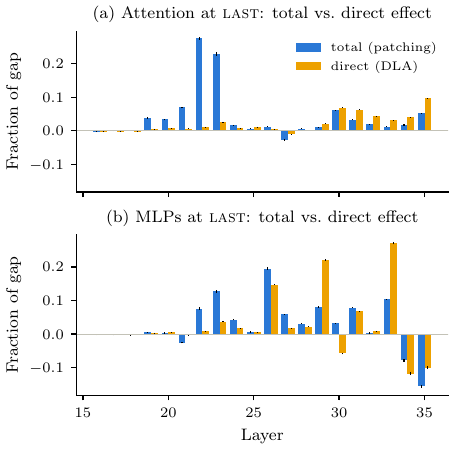}
\caption{Attention (a) and MLP (b) blocks at \textit{last}, from layer 16:
total effect (activation patching) vs.\
direct effect (direct logit attribution) of each block, as a fraction of the
clean$-$corrupt gap. Error bars: 95\% CIs.}
\label{fig:dla}
\end{figure}

\paragraph{Direct logit attribution.}
\label{app:dla}
We project the output of each block at \textit{last} onto the yes$-$no
unembedding, through the final normalization with its scale frozen at the
run's final residual stream, on the patching pairs (Figure~\ref{fig:dla}).
Such direct effects are small for intermediate components in general, since
their outputs are not yet in the output basis; we report them to show that
the readout heads' large effect is mediated by later layers. The readout
layers (22--23) write only 9\% of the clean$-$corrupt gap directly, whereas
layers 24--35 write 89\% of it, 51\% through their MLPs and 38\% through
their attention heads. Individual late MLPs act in both directions.

\section{Route Details}
\label{app:windows}

\begin{figure}
  \centering
  \includegraphics[width=\columnwidth]{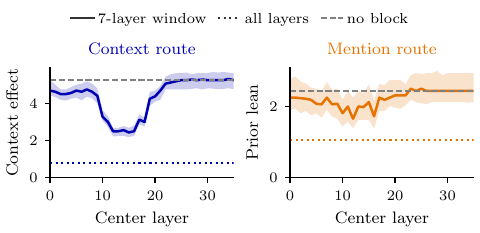}
  \caption{Seven-layer windows of the two routes. Left, \textcolor{ctx}{context route}: median context effect when the candidate is blocked from the context words; right, \textcolor{men}{mention route}: median prior lean when the title is blocked from the mention; 95\% CIs.}
  \label{fig:knockout}
\vspace{-\baselineskip}
\end{figure}

\paragraph{Layer windows.}
Figure~\ref{fig:knockout} repeats the knockouts of Section~\ref{sec:routes} in sliding seven-layer windows. Blocking the candidate from the context removes the most when the window is centered on layers 10--18, and blocking the title from the mention removes the most when it is centered on layers 10--16. In both cases the effect lost is smaller than with all layers blocked.

\paragraph{Heads of each route.}
We cut each head at the candidate from the context and, separately, from the mention, on development pairs, and rank heads by the share of each route's all-head cut they remove alone. The context route is concentrated: L15H0 alone removes 22\% of the context effect, the next heads (L15H2, L15H8, L18H14, L13H26) 7--11\% each, and no head removes more than 3\% of the prior lean. Across heads, the two shares are unrelated (Spearman $\rho = 0.07$). On the test pairs (Table~\ref{tab:head-routes}), the top ten context heads remove 64\% of the context effect when cut from the context and 3\% of the prior lean when cut from the mention, against at most 2\% for random heads of the same layers. The mention is instead read diffusely, consistent with its prior being built at the mention itself (Section~\ref{sec:routes}): the top 50 mention heads remove 20\% of the lean. Three heads (L17H24, L18H14, L18H22) rank high on both routes.

\begin{table}
\centering
\small
\setlength{\tabcolsep}{4pt}
\begin{tabular}{@{}lcc@{}}
\toprule
Heads cut & Ctxt effect lost, $\not\to$ctx. & Lean lost, $\not\to$ment. \\
\midrule
Top 5 context   & 40 ($-2$) & 1 ($-0$) \\
Top 10 context  & 64 ($-1$) & 3 ($-1$) \\
Top 20 context  & 70 (2)    & 5 (2) \\
\midrule
Top 10 mention  & 22 ($-3$) & 8 ($-0$) \\
Top 20 mention  & 21 ($-1$) & 11 (1) \\
Top 50 mention  & 21 ($-1$) & 20 (1) \\
\bottomrule
\end{tabular}
\caption{Cutting groups of heads at the candidate on the test pairs (\texttt{Qwen3-Reranker-4B}): share (\%) of the all-head cut's loss. Heads are ranked on development pairs; in parentheses, as many random heads per layer (mean of three draws), excluding the top 50 of either route. 95\% CIs within $\pm 6$ points.}
\label{tab:head-routes}
\vspace{-\baselineskip}
\end{table}

\begin{figure}
  \centering
  \includegraphics[width=\columnwidth]{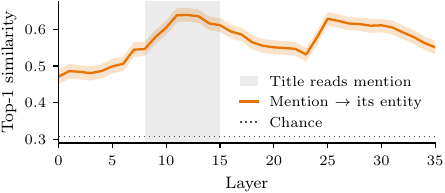}
  \caption{How often the candidate most similar to the mention's last-token
  state is its entity, by layer, on 4,192 unambiguous mentions (entity with at
  least 95\% of the counts, and gold); 95\% CIs.}
  \label{fig:enrichment}
  \vspace{-\baselineskip}
\end{figure}

\paragraph{Enrichment of the mention.}
\label{app:enrichment}
Figure~\ref{fig:enrichment} shows how the mention comes to resemble its entity.
We compare the mention's last-token state with each candidate's own state at the same layer (the mean over its description, read with an empty query; cosine, mentions and entities each centred over all of them).
On unambiguous mentions, the most similar candidate is the entity in 47--49\% of
cases up to layer~4, rising from layer~6 to 64\% at layer~12.

\paragraph{Beyond string matching.}
The prior lean is not only string matching: on the 265 test pairs whose two titles differ
only in their parenthetical, the reranker still leans toward the higher-prior entity
(median 1.06 logits, 95\% CI $[0.75, 1.62]$).

\section{The Match Direction}
\label{app:direction}

\begin{figure}[t]
\centering
\includegraphics[width=\columnwidth]{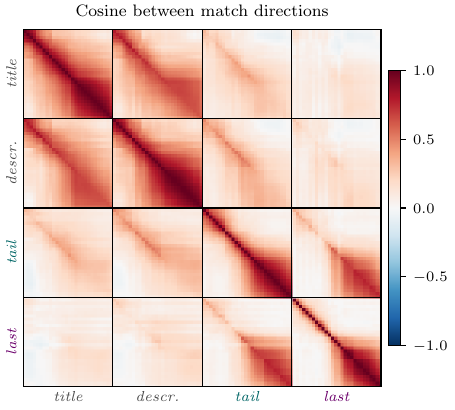}
\caption{Cosine between the match directions of every (segment, layer) pair: 
segments in prompt order, layers 8--35
increasing within each block.}
\label{fig:directions}
\vspace{-\baselineskip}
\end{figure}

\paragraph{Evolution.}
Figure~\ref{fig:directions} compares the match directions
across positions and layers. The title and
description share one (cosine 0.64--0.83 at the same layer), and
\textit{tail} and \textit{last} converge on another from layer~20 on
(0.61--0.77). Within each position, the direction rotates through the middle
layers and stabilizes only after layer~24: from layer 16 to 32, its cosine
with itself falls to 0.30 at the title and 0.01 at \textit{last}. Attention
thus carries the signal between positions rather than a fixed vector.
Through layer 18 the direction is nearly orthogonal to the yes--no unembedding at \textit{tail} and \textit{last} ($|\cos|\le0.03$; random: 0.02), rising to 0.29 only in the layers that write the score.

\paragraph{Both routes use it.}
The mention route writes along nearly the same direction as the context (cosine 0.81--0.92 at \textit{tail} and \textit{last} from layer~20 on).
Table~\ref{tab:rescue} patches at the input of layer~22, before the layers that write the score, between the intact run and a run with one route cut in every layer, and Table~\ref{tab:remove_match} removes the direction.
Across ZELDA benchmarks, removing it in layers 16--35 costs 11--38 points (12 on AIDA, WNED and CWEB; Shadow falls below chance), whereas removing the unembedding direction costs at most 6 and a random direction none.

\paragraph{A trained direction.}
The match direction is a mean difference, which need not be the direction the
model reads. We therefore train one with distributed alignment search:
at the same site, an orthonormal basis of $k$ directions
for \textit{tail} and one for \textit{last}, such that patching the intact
run's projection on it into the cut run (rescue), or the cut run's into the
intact run (disruption), reproduces the source run's score (squared error over
both routes, 500 development pairs disjoint from those that chose the site, two
epochs). On the test pairs (Table~\ref{tab:rescue}), one trained direction
restores 90\% of the lean and 79\% of the context effect, and two directions
restore 105\% and 93\%, as much as the full residual stream; in disruption,
both reproduce at least as much of each cut as the full residual stream. Their
complements restore almost nothing ($|\cdot|\le0.11$). A direction trained on
the context route is nearly the same (cosine 0.90 at \textit{tail}, 0.92
at \textit{last}) and restores 94\% of the lean.
The complement holds 94--98\% of the context route's change at the site, yet
restores none of its effect~\citep{makelovThisSubspaceYou2023a}.

\begin{table}[t]
\centering
\small
\begin{tabular}{@{}lcccc@{}}
\toprule
 & \multicolumn{2}{c}{Rescue} & \multicolumn{2}{c}{Disruption} \\
\cmidrule(lr){2-3}\cmidrule(l){4-5}
Patched & Lean & Context & Lean & Context \\
\midrule
Full residual        & 0.95 & 0.86 & 0.84 & 0.84 \\
Match direction      & 0.87 & 0.55 & 0.67 & 0.67 \\
Orthogonal compl.    & 0.17 & 0.16 & $-$0.02 & 0.28 \\
Random (matched)     & $\le$0.04 & $\le$0.02 & $\le$0.05 & $\le$0.01 \\
\midrule
DAS, 1 direction     & 0.90 & 0.79 & 1.07 & 0.85 \\
Orthogonal compl.    & $-$0.09 & 0.00 & 0.11 & 0.03 \\
DAS, 2 directions    & 1.05 & 0.93 & 1.05 & 0.96 \\
DAS, context only    & 0.94 & 0.83 & 0.83 & 0.89 \\
\bottomrule
\end{tabular}
\caption{Patching \textit{tail} and \textit{last} at the input of layer~22. Rescue: share of the prior lean (mention route cut) or context effect (context route cut) restored when the cut run receives the intact run's activation; disruption: share of the cut's effect reproduced when the intact run receives the cut run's. Match direction: only the projection on it is patched; orthogonal complement: everything but that projection; random: directions orthogonal to the match direction, shifted by the same amount. DAS: directions trained on development pairs to make the patch reproduce the source run's scores, on both routes unless stated; its orthogonal complement is everything but the trained direction.}
\label{tab:rescue}
\end{table}

\begin{table}
\centering
\small
\begin{tabular}{@{}lccccc@{}}
\toprule
Removed & Layers & Context & Lean & Acc. & Top-1 \\
\midrule
None           & --     & 5.2 & 2.4 & 62.0 & 100 \\
Match dir.     & 16-35 & 0.0 & 0.0 & 32.6 & 42.9 \\
Match dir.     & 16-23 & 1.0 & 0.8 & 54.0 & 78.7 \\
Top 16 PCs     & 16-35 & 5.8 & 2.2 & 64.7 & 89.8 \\
Unemb. dir.    & 16-35 & 0.9 & 0.4 & 61.9 & 90.0 \\
\bottomrule
\end{tabular}
\caption{Removing the match direction: each candidate's projection on the match
direction of \textit{tail} and \textit{last} is replaced by its average over
prompts. The output of the last layer is left untouched. Context, Lean: median
context effect and prior lean (logits); Top-1: contexts (\%) whose top-1 candidate
is unchanged.}
\label{tab:remove_match}
\vspace{-\baselineskip}
\end{table}

\section{Interventions and Early Readout}
\label{app:behavior}

\begin{figure}
\centering
\includegraphics[width=\columnwidth]{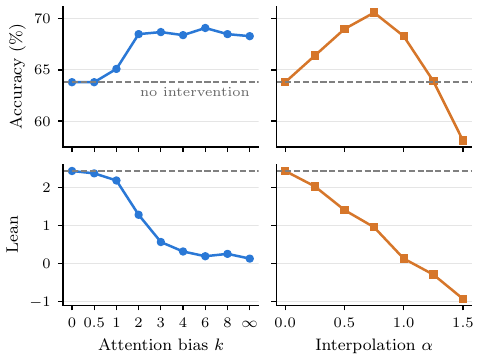}
\caption{Accuracy and prior lean on the dev pairs when the candidate's
attention to the mention is down-weighted by a bias $k$ (left) or the
score interpolated as $s - \alpha\,(s - s_{\not\to})$ (right). Dashed: no
intervention.}
\label{fig:soften}
\vspace{-\baselineskip}
\end{figure}

\paragraph{Softening the cut.}
Figure~\ref{fig:soften} shows the interventions on the dev pairs. Interpolating the original and mention-cut scores, $s-\alpha(s-s_{\not\to})$, peaks at $\alpha=0.75$; we use the same $\alpha$ to interpolate with the masked score, $s-\alpha(s-c)$, in Tables~\ref{tab:replace} and~\ref{tab:corrections}. Down-weighting the candidate's
attention to the mention by a bias $k$ on its pre-softmax logits, instead of cutting it, gains as much for $k\geq2$. Amplifying the context route instead gains little: biasing the candidate's attention toward the context gains at most 0.4 points, and extrapolating away from the context-cut score, $s+\beta(s-s_{\not\to c})$, 2.5 points, against 7.1 for the interpolated mention cut.

\paragraph{Cutting versus masking.}
In a single pass on the held-out pairs, cutting the candidate from the mention
gains 5.7 points; cutting \textit{tail} and \textit{last}
from it gains 0.7, adding them to the candidate cut changes
little (5.5), and cutting every later position gives 4.2. Masking the
mention in the input gains more, 8.3 points, and raises the
context effect from 5.2 to 6.8, because the placeholder itself is read:
cutting the candidate from it removes half of the extra gain (6.1), and
cutting every later position from it gives exactly the internal cut of the mention from every position (4.1 vs.\ 4.2 points, context effect 5.4 and error-identification AUROC 0.77 for both).

\paragraph{Corrections on the pairs and ShadowLinks.}
Table~\ref{tab:corrections} gives the accuracy of the corrections whose error identification is in
Table~\ref{tab:intervention}, with two baselines that use no internals beyond a second pass or the prior.
Context-aware decoding~\cite{shiTrustingYourEvidence2024} extrapolates the score away from a pass without the
context, $s+\beta\,(s-s_{\text{name}})$, with $\beta=1$; subtracting the log prior scores $s-w\log\hat P(e\mid m)$,
with $w=0.25$. Both settings are chosen on the dev pairs. Removing mention influence beats both on the pairs, and
the interpolated cut matches context-aware decoding on Shadow. Table~\ref{tab:prior_split} splits its gains by whether the mention prior's top choice is the gold entity.

\begin{table}
\centering\small
\newcommand{\sig}{\rlap{$^\dagger$}}
\begin{tabular}{lccc}
\toprule
 & Pairs & Shadow & Top \\
\midrule
Reranker                              & 62.0 & 41.8 & 59.7 \\
\quad fine-tuned for ED                & --   & 41.8 & 63.1\sig \\
Context-aware decoding                & 65.1\sig & \textbf{44.8}\sig & 61.5\sig \\
Log prior subtracted                  & 62.7 & 44.1\sig & 58.6\sig \\
\addlinespace
\multicolumn{4}{l}{Mention influence reduced:} \\
\quad cut                             & 67.7\sig & 43.6 & 60.8 \\
\quad cut, interpolated               & 69.1\sig & \textbf{44.8}\sig & 62.7\sig \\
\quad masked (1 pass)                  & 70.3\sig & 43.6 & 61.8 \\
\quad masked, interpolated             & 70.9\sig & 44.5\sig & 62.3\sig \\
\addlinespace
Linear readout (layer 24)              & \textbf{71.6}\sig & 44.2\sig & \textbf{62.9}\sig \\
\bottomrule
\end{tabular}
\caption{Accuracy (\%) of the corrections of Table~\ref{tab:intervention}. $^\dagger$Differs significantly from
the reranker; bold: best result with the base reranker. The fine-tuned model's pairs are rebuilt from its own scores
(Appendix~\ref{app:replications}).}
\label{tab:corrections}
\end{table}

\begin{table}
\centering
\small
\setlength{\tabcolsep}{3pt}
\begin{tabular}{lccc}
\toprule
 & Shadow & Top & AIDA \\
\midrule
Prior right (\%) & 13.3 & 43.7 & 67.1 \\
\quad prior right & 87.5 $\to$ 86.7 & 86.8 $\to$ 88.4 & 92.6 $\to$ 91.1 \\
\quad prior wrong & 34.8 $\to$ 38.4 & 38.7 $\to$ 42.8 & 48.1 $\to$ 58.9 \\
\quad all         & 41.8 $\to$ 44.8 & 59.7 $\to$ 62.7 & 77.9 $\to$ 80.5 \\
\bottomrule
\end{tabular}
\caption{Accuracy (\%) of the reranker $\to$ interpolated mention route cut, split by whether the mention prior's top choice is the gold entity.}
\label{tab:prior_split}
\vspace{-\baselineskip}
\end{table}

\paragraph{Early linear readout.}
We fit a ridge regression from the residual stream at \textit{last},
layer 24, to the gold-candidate indicator, on the dev pairs.
Representations and targets are centered within each context.
For error identification, we score the original winner's margin over
its strongest alternative; for accuracy, we select the readout's winner.
A corresponding final-layer readout reaches 72.1\% pair accuracy,
versus 71.6\% at layer 24; their difference is inconclusive.
Omitting the final 12 transformer blocks, final normalization, and
vocabulary projection, and applying the readout directly at layer 24,
increases median throughput over five runs, on 256 candidate prompts sampled equally from \textit{Pairs} and ShadowLinks,
from 38.7 to 58.3 prompts/s at batch size 4, and from 36.0 to 54.2 at batch size 8.
Fitted on the data used for re-weighting and combined with the link prior, the layer-24
readout gains 4.1 points on average over the ten sets of Table~\ref{tab:replace},
significantly on nine, in a single pass (Table~\ref{tab:readout_prior}).

\begin{table}
\centering\small
\begin{tabular}{lccc}
\toprule
 & Reranker & Readout + link prior & $\Delta$ \\
\midrule
Pairs    & 62.0 & 69.2$^\dagger$ & +7.2 \\
Shadow   & 41.8 & 41.9 & +0.1 \\
Top      & 59.7 & 63.6$^\dagger$ & +3.9 \\
Natural  & 78.8 & 83.5$^\dagger$ & +4.7 \\
AIDA     & 77.9 & 82.6$^\dagger$ & +4.6 \\
WNED     & 75.6 & 79.6$^\dagger$ & +4.0 \\
CWEB     & 70.0 & 74.3$^\dagger$ & +4.2 \\
TWEEKI   & 77.6 & 80.1$^\dagger$ & +2.6 \\
Reddit-P & 87.3 & 91.2$^\dagger$ & +3.8 \\
Reddit-C & 85.6 & 91.7$^\dagger$ & +6.1 \\
\midrule
Mean $\Delta$ & & & +4.1 \\
\bottomrule
\end{tabular}
\caption{Accuracy (\%) of the layer-24 readout combined with the link prior, in a single pass. $^\dagger$: significant gain.}
\label{tab:readout_prior}
\vspace{-\baselineskip}
\end{table}

\paragraph{Context-only prompting.}
We replace the reranker's instruction by one of three paraphrases asking it to rely on the context rather than
on the name, chosen by mean accuracy on the development pairs and natural development mentions (64.6/79.7, against
63.8/79.8 for the native instruction). The chosen instruction reads: \textit{``Given a text with a mention
enclosed between the `[' and `]' characters, retrieve the entity that the mention refers to. Use the marked
mention only to locate the reference, and base the decision on the evidence in the surrounding text, not on
which entity the name usually refers to.''} Only the instruction changes; candidates and mentions are those of
Table~\ref{tab:replace}. Accuracy changes by $-0.7$ to $+1.3$ points, significantly only on Top (gain) and WNED
(loss). Unlike removing the route, the instruction does not correct errors where the corpus prior is wrong
(AIDA: 48.1\% $\to$ 48.2\%, against 58.9\% with the interpolated cut). The mention route is not reduced: measured
as before with the mention masked, its within-mention spread relative to the context part is larger under the
instruction on every benchmark (ZELDA 0.61 $\to$ 0.71), the fitted route weight is unchanged ($b/a=0.25$), and
replacing the route gains as much on the prompted scores as on the native ones (mean $+3.4$ for both).

\section{Replacing the Mention Route}
\label{app:replace}

Table~\ref{tab:route_prior} uses each model's route alone as a prior: off the shelf, it falls short of link counts on the natural benchmarks except AIDA for \texttt{Qwen3-14B}, and beats them on Shadow, where link counts are wrong by construction; fine-tuned, it beats them everywhere.
Table~\ref{tab:replace_models} replaces the route in every model, with
$(a, b, g)$ fitted per model: 42 of 60 cases improve significantly. Three of
the four significant losses, \texttt{Qwen3-14B} on AIDA and \texttt{Qwen3-Reranker-4B-ED} on
CWEB and Reddit-P, are where the route already beats link counts. The fourth, \texttt{Qwen3-4B} on
AIDA, is in the model whose mention route reads the most context, so
down-weighting the route also discards context evidence.

The over-weighting does not depend on the link counts: fitted without them, every model
still down-weights its mention route ($b/a=0.39$--$0.73$, all 95\% CIs below 1).
Nor does it depend on the context pairs: fitted with link counts on the natural development mentions alone, every model again down-weights its route ($b/a$ = 0.37--0.71, all 95\% CIs below 1), and the mean gain is 3.2 points, against 3.1 with the pairs.
Yet the route remains useful: with link counts, dropping it ($b=0$) lowers the mean gain in every model, from 3.1
to 1.9 points on average.

\begin{table}
\centering\small\setlength{\tabcolsep}{2.5pt}
\resizebox{\columnwidth}{!}{\begin{tabular}{lccccccc}
\toprule
 & Link & R-4B & R-8B & Q-4B & L-8B & Q-14B & R-4B-ED \\
\midrule
Pairs & 39.0 & 26.9 & 31.9 & \textbf{45.2} & 35.8 & \textbf{47.0} & \textbf{60.9} \\
Shadow & 13.2 & \textbf{16.7} & \textbf{19.7} & \textbf{22.2} & \textbf{14.7} & \textbf{33.6} & \textbf{34.7} \\
Top & 46.5 & 22.9 & 30.2 & 31.0 & 20.7 & 40.6 & \textbf{55.1} \\
Natural & 75.9 & 50.2 & 51.0 & 57.1 & 48.1 & 61.5 & \textbf{80.4} \\
AIDA & 59.7 & 39.4 & 33.5 & 54.0 & 36.3 & \textbf{65.0} & \textbf{77.9} \\
WNED & 53.2 & 32.9 & 36.2 & 46.3 & 33.1 & 50.3 & \textbf{73.1} \\
CWEB & 61.9 & 33.5 & 38.0 & 41.8 & 38.2 & 48.8 & \textbf{67.7} \\
TWEEKI & 71.0 & 57.6 & 60.4 & 42.1 & 40.8 & 63.8 & \textbf{76.3} \\
Reddit-P & 91.3 & 57.5 & 45.1 & 56.5 & 39.6 & 56.7 & \textbf{94.2} \\
Reddit-C & 87.7 & 59.1 & 61.4 & 51.2 & 29.7 & 58.0 & \textbf{93.9} \\
\bottomrule
\end{tabular}}
\caption{Accuracy (\%) of the link prior and of each model's mention route used as a prior. Bold: the route beats the link prior. On mentions with at least two candidates, the gold among them.}
\label{tab:route_prior}
\vspace{-\baselineskip}
\end{table}

\begin{table*}[t]
\centering\small
\begin{tabular}{@{}lcccccc@{}}
\toprule
 & R-4B & R-8B & R-4B-ED & Qwen3-4B & Llama-3.1-8B & Qwen3-14B \\
\midrule
$b/a$ & 0.25 & 0.35 & 0.34 & 0.63 & 0.44 & 0.50 \\
\midrule
Pairs & 62.0$\to$67.8$^\dagger$ & 64.9$\to$68.8$^\dagger$ & 74.3$\to$79.2$^\dagger$ & 65.1$\to$64.3 & 66.8$\to$68.8$^\dagger$ & 69.9$\to$71.0 \\
Shadow & 41.8$\to$42.1 & 41.4$\to$43.4$^\dagger$ & 41.8$\to$43.9$^\dagger$ & 39.5$\to$38.8 & 40.7$\to$40.4 & 43.3$\to$42.7 \\
Top & 59.7$\to$65.8$^\dagger$ & 62.6$\to$65.8$^\dagger$ & 63.1$\to$65.6$^\dagger$ & 58.4$\to$62.7$^\dagger$ & 60.6$\to$65.2$^\dagger$ & 62.6$\to$65.4$^\dagger$ \\
Natural & 78.8$\to$83.5$^\dagger$ & 80.0$\to$81.8$^\dagger$ & 87.3$\to$87.9 & 76.4$\to$81.8$^\dagger$ & 74.7$\to$80.9$^\dagger$ & 81.2$\to$83.7$^\dagger$ \\
AIDA & 77.9$\to$79.2$^\dagger$ & 76.2$\to$76.2 & 85.4$\to$85.5 & 80.0$\to$76.5$^\ddagger$ & 77.9$\to$79.5$^\dagger$ & 83.8$\to$81.0$^\ddagger$ \\
WNED & 75.6$\to$77.5$^\dagger$ & 75.1$\to$77.4$^\dagger$ & 84.4$\to$84.6 & 74.9$\to$76.3$^\dagger$ & 74.7$\to$77.4$^\dagger$ & 79.2$\to$80.2$^\dagger$ \\
CWEB & 70.0$\to$73.3$^\dagger$ & 70.5$\to$73.2$^\dagger$ & 75.0$\to$74.0$^\ddagger$ & 67.1$\to$72.4$^\dagger$ & 64.9$\to$71.3$^\dagger$ & 70.1$\to$73.6$^\dagger$ \\
TWEEKI & 77.6$\to$79.3 & 78.4$\to$79.0 & 81.6$\to$82.1 & 72.3$\to$78.1$^\dagger$ & 72.8$\to$78.4$^\dagger$ & 78.0$\to$80.3$^\dagger$ \\
Reddit-P & 87.3$\to$91.7$^\dagger$ & 90.2$\to$92.7$^\dagger$ & 95.2$\to$94.2$^\ddagger$ & 80.9$\to$90.2$^\dagger$ & 77.4$\to$88.1$^\dagger$ & 83.5$\to$90.9$^\dagger$ \\
Reddit-C & 85.6$\to$90.3$^\dagger$ & 90.1$\to$92.6$^\dagger$ & 94.2$\to$92.9 & 77.6$\to$89.3$^\dagger$ & 68.8$\to$86.4$^\dagger$ & 80.4$\to$89.0$^\dagger$ \\
\midrule
Mean $\Delta$ & $+3.4$ & $+2.1$ & $+0.8$ & $+3.8$ & $+5.7$ & $+2.6$ \\
\bottomrule
\end{tabular}
\caption{Replacing the mention route in every model (reranker $\to$ replaced accuracy, \%). $^\dagger$/$^\ddagger$: significant gain/loss.}
\label{tab:replace_models}
\end{table*}

\section{Name Swaps}
\label{app:alias}

\paragraph{Design.}
To change the prior while holding everything else fixed, we replace the
bracketed mention $m$ of each test pair by another anchor text $m'$ of its
two referents. The rest of the window, including repeats of $m$, and the
candidate set $C(m,T)$ are unchanged. For each pair, we collect the surface
forms that link to $A$ or $B$ at least three times in total and differ from
$m$ after normalization. We keep up to four of them, spread evenly over the
prior contrast
$\Delta p(m') = \log \hat P(A \mid m') - \log \hat P(B \mid m')$,
computed from the same anchor counts as $\phi_{\text{prior}}$. 
As a control, we also insert a \emph{foreign} name:
the mention of another pair, with no link to any candidate.
Every candidate is scored with each name in both
contexts, with \texttt{Qwen3-Reranker-4B}.

\paragraph{The name decides.}
Table~\ref{tab:alias} gives accuracy in each context by the prior contrast of
the inserted name, leaving out names identical to a candidate's title. In
contexts that refer to $A$, accuracy rises from 21\% when the name's link
prior strongly favors $B$ to 80\% when it favors $A$. In contexts that refer
to $B$, it falls from 83\% to 26\%.
With the foreign name, which carries no prior over the candidates, the
scores track those with the mention masked (Pearson $r = 0.95$), and the
mention route shrinks from a standard deviation of 1.92 to 0.70 logits within
a context.

\paragraph{The prior adds to the context.}
Let $\delta(T, m') = d(T, m') - d(T, m)$ be the change in
$d(T) = s_\theta(m,T,A) - s_\theta(m,T,B)$ when $m'$ replaces $m$. If the
name and context contribute separately, $\delta$ does not depend on
context. Across swaps, $\delta(T_A, m')$ and $\delta(T_B, m')$ correlate at
0.77, and the shared component,
$\tfrac12(\delta(T_A) + \delta(T_B))$, carries 88\% of their variance (86\% without title-identical names).

\begin{table}[t]
\centering
\small
\begin{tabular}{rcc}
\toprule
$\Delta p(m')$ & Context of $A$ & Context of $B$ \\
\midrule
$< -4$          & 20.7 & 82.6 \\
$[-4, -2)$      & 35.1 & 75.5 \\
$[-2, -0.5)$    & 39.1 & 72.4 \\
$[-0.5, 0.5)$   & 64.4 & 57.5 \\
$[0.5, 2)$      & 80.8 & 36.8 \\
$[2, 4)$        & 78.1 & 34.4 \\
$\geq 4$        & 80.0 & 25.6 \\
\midrule
Original name   & 75.1 & 48.9 \\
Foreign name    & 68.3 & 64.2 \\
\bottomrule
\end{tabular}
\caption{Accuracy (\%) of Qwen3-Reranker-4B in each context of a test pair when
the mention is replaced by another anchor text of its referents, binned by
the inserted name's prior contrast
$\log \hat P(A \mid m') - \log \hat P(B \mid m')$; names identical to a
candidate title are left out. $A$ is the entity with the higher prior under
the original name.}
\label{tab:alias}
\vspace{-\baselineskip}
\end{table}

\paragraph{Fine-tuning.}
To separate what the name's link counts add from its spelling, we regress the
score within each context, with fixed effects for the name and the candidate,
on $\log \hat P(e \mid m')$ and on the name's string similarity to each title.
Scored on the same prompts, \texttt{Qwen3-Reranker-4B-ED} follows the link prior beyond the string almost
twice as much as \texttt{Qwen3-Reranker-4B} (0.58 against 0.33 logits per unit),
and the variance the link prior alone explains triples (0.059 against 0.019). The
name still decides: accuracy rises from 26\% to 93\% across the bins of
Table~\ref{tab:alias} in contexts of $A$, and falls from 97\% to 29\% in
contexts of $B$. Its effect is slightly less context-invariant (84\% against
88\%), as the fine-tuned route also reads the context.